\documentclass[11pt,letterpaper]{article}
\usepackage[margin=1in]{geometry}
\usepackage[T1]{fontenc}
\usepackage{times}
\usepackage{graphicx,booktabs,array,amsmath,amssymb,amsthm}
\usepackage[numbers,sort]{natbib}
\usepackage[colorlinks=true,allcolors=blue]{hyperref}
\hypersetup{pdftitle={Modular Counting in Fast-Weight Memories with Frozen Gradients}}
\newcommand{\doi}[1]{doi: \begingroup\urlstyle{rm}\href{https://doi.org/#1}{\nolinkurl{#1}}\endgroup}
\newcommand{\RR}{\mathbb R}
\newcommand{\norm}[1]{\lVert #1\rVert}
\newcommand{\sd}[1]{{\scriptstyle\,\pm#1}}

\newtheorem{theorem}{Theorem}[section]
\newtheorem{proposition}[theorem]{Proposition}

\theoremstyle{definition}

\title{Modular Counting in Fast-Weight Memories with Frozen Gradients}
\author{%
  Yunhe Li\textsuperscript{1,}\thanks{Equal contribution.}\quad
  Haoyu Zhang\textsuperscript{3,}\footnotemark[1]\quad
  Tao Jiang\textsuperscript{2,}\footnotemark[1]\quad
  Linqi Song\textsuperscript{1,}\thanks{Corresponding author.}\\
  {\normalsize
    \textsuperscript{1}CityU HK\qquad
    \textsuperscript{2}UCAS\qquad
    \textsuperscript{3}UCSD}%
}
\hypersetup{pdfauthor={Yunhe Li, Haoyu Zhang, Tao Jiang, Linqi Song}}

\date{}
\makeatletter
\renewcommand{\@maketitle}{%
  \begingroup
    \centering
    \let\footnote\thanks
    {\LARGE\@title\par}
    \vskip 1.5em
    {\large\begin{tabular}[t]{c}\@author\end{tabular}\par}
    \vskip 2.85em
  \endgroup}
\makeatother
\renewenvironment{abstract}
  {\small
   {\centering\bfseries\abstractname\par}
   \vskip 2.35pt
   \setlength{\leftskip}{.75em}
   \setlength{\rightskip}{\leftskip}
   \setlength{\parindent}{1.5em}}
  {\par}
\AddToHookNext{env/figure/before}{\begingroup
  \setlength{\intextsep}{6pt}
  \setlength{\abovecaptionskip}{4pt}}
\AddToHookNext{env/figure/after}{\endgroup}

\begin{document}
\maketitle
\begin{abstract}
Mini-batch test-time training evaluates every gradient in a block at the same incoming weights. We ask how closely a memory can track one prototype per residue modulo $m$ and how many states it needs for exact prediction. We assume unit retention and a fixed write coefficient per symbol for counting. For fixed incoming weights, the next states for successive increment counts form an arithmetic progression, even with a nonlinear predictor. For two-token blocks and $m\ge3$, we prove that the minimum worst-case tracking error is $\tfrac12\sin(\pi/m)$ times the minimum prototype separation. We achieve this minimum with a two-dimensional memory whose prototypes form a regular polygon. At any fixed relative tolerance in $(0,1/2)$, the largest feasible block size grows as $\sqrt m$. With smooth convex losses and positive step sizes, exact counting requires at least $C+m$ reachable states for block size $C\ge2$ and modulus $m\ge2$. Our counter uses one scalar weight that takes exactly $C+m$ values. General smooth losses save one state only for parity with odd $C$. In a six-token test for linear memories, we relate the separation of intermediate states to the error in returning to the initial weights. Freezing gradients breaks a learned three-cycle even when we match the write coefficients. At modulus 13, both our two-dimensional construction and memories trained with random Fourier features counted correctly on test sequences of up to 4096 tokens. Only the construction met the one-step error target of one eighth of the minimum separation.
\end{abstract}

\section{Introduction}
A test-time training (TTT) layer stores information about a sequence in the weights of a predictor \citep{sun2024learning}. When the layer updates its weights after each token, the first write changes the predictor that evaluates the next token. Mini-batch TTT evaluates all gradients at the start of a block. The layer can therefore compute the token gradients in parallel and combine them in a single weighted sum \citep{sun2024learning,zhong2026rethinking}. We ask what a memory can still compute when all those gradients share an evaluation point.

\begin{figure}[htbp]
\centering
\includegraphics[width=.97\linewidth]{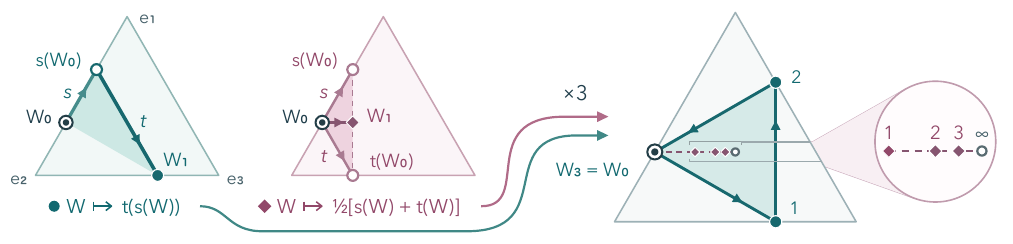}
\caption{Two swaps under sequential updates (left) and the frozen mean (middle). Only sequential updates close the three-cycle (right).}
\label{fig:feedback}
\end{figure}

Consider a memory that tracks an object as we swap pairs of positions. The first swap exchanges positions 1 and 2, and the second exchanges positions 1 and 3. Repeating this pair three times takes an object initially at position 1 through positions 2 and 3 and back to 1. A sequential linear memory implements each swap with one gradient step \citep{grazzi2025unlocking,siems2025deltaproduct,li2026strict}. In Figure~\ref{fig:feedback}, we start at $(1,2,0)/3$ and use step size two for $s=(12)$ and $t=(13)$. For the frozen mean, we evaluate both swap gradients at the same starting weights and take one step using their average.

\newpage
We examine whether any choice of write coefficients allows a linear memory with frozen gradients to cycle through three distinct states. We show that the squared return distance equals the sum of three squared distances between states with different labels. Hence exact return forces the intermediate states to coincide, even with order-dependent coefficients. This test takes six tokens and works in every dimension. We replay it in five trained models, keeping the write coefficients fixed as we change where we evaluate the second gradient. All five models predict the correct cycle under sequential updates and alternate between two labels under frozen updates.

Within a single block, reversing the order of the two swaps changes the object's final position. We next study modular counting, where only the number of increments determines how much the count changes. We use one symbol for an increment and another for a neutral token, with a fixed write coefficient for each symbol. With unit retention, a memory keeps the incoming weights and adds the frozen writes. We allow a nonlinear predictor and ask how well these updates can track a running count modulo $m$.

We distinguish two goals in modular counting. First, we might want the weights to return near a single reference point, or \emph{prototype}, for each residue. We measure the worst error over all histories relative to the smallest distance between prototypes. For two-token blocks, we determine the best possible error for every $m\ge3$. The relative error falls as the number of residues grows. In particular, it exceeds $1/8$ at $m=12$ and falls below $1/8$ at $m=13$. At any fixed relative tolerance between zero and one half, we bound the largest feasible block size above and below by constant multiples of $\sqrt m$.
Second, we might only need one readout that gives the right answer after every block. Two prefixes with even parity can lead to different states if the readout remains correct on every continuation of either prefix. We find the exact number of distinct weights a counter needs. For example, with $C=32$ tokens per block, parity requires at least 17 weights for each answer. One scalar coordinate suffices to hold all 34 values. The number of reachable states can thus grow with the block size even when the dimension stays fixed.

Even a counter with the minimum number of states may require a nonlinear readout. In our scalar parity counters, we compare three blocks that start from the same reachable weight. The weight after one flip equals the average of the weights after zero and two flips. Only the one-flip block changes parity, so a linear classifier must misclassify at least one of the three outcomes. On each of our three counters, a small ReLU network \citep{nair2010rectified} learned every label in at least four of five runs (Figure~\ref{fig:decode}).

We find that models with identical counting accuracy can have substantially different prototype errors. At modulus 13, our explicit construction and all five models trained with random Fourier features \citep{rahimi2007random,tancik2020fourier} counted correctly on test sequences of up to 4096 tokens. We then reset to each prototype to test one update at a time. Only the construction met the one-eighth tolerance on every transition (Table~\ref{tab:polygon-fit}). In trained parity models, changing the sign of one retention gate can erase the ability to count. In successful models with retention gates of opposite signs, states representing the same parity could still lie far apart. We therefore measure the geometry of the weights alongside prediction accuracy.

\noindent We summarize our main contributions below.
\begin{itemize}
\setlength{\itemsep}{3pt}
\item \textbf{Cycle closure.} We relate state separation to return error on a repeated block and bound the trajectory diameter needed for reliable predictions (Section~\ref{sec:linear}).
\item \textbf{Optimal prototype error.} We derive a second-difference identity for signed gates. With unit retention we obtain the optimal two-token error, the $\Theta(\sqrt m)$ block-size law and a necessary frequency condition for improving on quadratic losses on a regular polygon (Sections~\ref{sec:multiplicity} and~\ref{sec:prototype}).
\item \textbf{State complexity.} We determine the minimum number of reachable states for all $C,m\ge2$. We also bound their diameter for a given output separation and readout Lipschitz constant (Section~\ref{sec:readout}).
\item \textbf{Experiments on trained memories.} We test the update rule, gate signs and loss features in trained counters. We also isolate the effect of row normalization in pretrained E$^2$-TTT \citep{zhong2026rethinking} (Sections~\ref{sec:empirical} and~\ref{sec:implementation}).
\end{itemize}

\newpage
\frenchspacing
\section{Related work}\label{sec:discussion}

\paragraph{Fast-weight memories.}
Early fast-weight models let one network write the weights of another
\citep{schmidhuber1992fast}. A memory can store recent activations by
adding decaying outer products \citep{ba2016using}. With the delta rule
\citep{widrow1960adaptive}, it first retrieves the value at a key and
writes a correction based on the prediction error \citep{schlag2021linear}.
TTT generalizes this idea by fitting a linear predictor or an MLP as
the sequence arrives \citep{sun2024learning}. \citet{wang2026regression}
relate such memories through the regression weights, predictor class
and optimizer. \citet{hu2026error} isolates the contribution of the
prediction to each write in trained TTT layers. In our replay, we
keep the keys and values fixed and change which weights produce
the prediction.

\paragraph{Parallel gradient updates.}
For the linear delta rule, \citet{yang2024parallelizing} preserve
the sequential updates by composing rank-one modifications of the
identity in parallel. For nonlinear memories, ParaTTT
iteratively refines the gradient trajectory \citep{loo2026parattt},
while GradLev predicts activation gradients to recover that trajectory
when the predictions are consistent \citep{liu2026gradlev}.
Mini-batch TTT evaluates all gradients at the incoming weights~\citep{sun2024learning}. Large Chunk Test-Time Training (LaCT) combines large blocks with local attention
\citep{zhang2025lact}. On a LaCT model, \citet{li2026deltattt} compare
refreshing the evaluation point between blocks with keeping it fixed
throughout the sequence. We refresh it between blocks and study the effect of sharing
it within each block. Even then, token order can matter.
Titans uses momentum to carry past gradients into later updates
\citep{behrouz2025titans}. With gradients held fixed, E$^2$-TTT computes
exactly how decay and momentum at later tokens rescale earlier writes
\citep{zhong2026rethinking}. Our linear result allows any coefficients
that depend on the ordered block.

\paragraph{State tracking and stability.}
Formal language results distinguish state updates that require
composing permutations from simpler transitions that reset a state
\citep{merrill2024illusion,sarrof2024expressive}. StateBench tests
models across a hierarchy of such problems \citep{petty2026statebench}.
In linear recurrent networks, negative eigenvalues enable alternation
\citep{grazzi2025unlocking}, and products of reflections implement
permutations \citep{siems2025deltaproduct}.
A second question is how long a model can keep these states distinguishable.
\citet{chung2026error} relate prediction errors in affine trackers to
the spread of states within each class. Under perturbations from
a finite-precision parallel scan, affine recurrences that track reliably
at every length can depend only on a bounded suffix
\citep{brandoit2026length}. For gradient updates,
\citet{li2026strict} bound the number of reliable output switches
under strictly stable sequential steps and construct swaps at the
stability boundary. Their restriction on cycle length applies to a
single rank-one write \citep[Cor.~11]{li2026strict}. We allow a sum of rank-one writes within each block and ask whether two swaps still
compose when both gradients use the same weights. Our six-token
test applies in exact arithmetic without a step-size bound.

\paragraph{Modular counting.}
A single input-dependent complex diagonal layer can track finite
Abelian groups at finite precision \citep{shakerinava2026limits}.
For the diagonal recurrences studied by
\citet{nowak2026algebraic}, unsigned integers allow even-modulus
counters that floating-point arithmetic rules out. We work in real
arithmetic and ask how summing the writes constrains a counter.
In Deep Sets, a readout acts on a sum of element features
\citep{zaheer2017deep}. On a finite alphabet, such a sum can preserve
every token count within a block \citep{xu2019powerful}. For continuous set functions,
the dimension of this sum can limit what a decoder can express
\citep{wagstaff2019limitations}. Across blocks, the same memory must
also update the residue from every reachable weight. We determine the optimal two-token error with one prototype per residue and the minimum state count when multiple states may share a label.

\section{Fast-weight updates and block boundaries}\label{sec:setup}
We divide the input sequence into blocks of $C$ tokens from a finite alphabet $\Sigma$.
The state of a single memory layer consists of its fast weights $W$.
We use the Euclidean norm for vectors and the Frobenius norm for matrices.
For token $x$, the sequential update is
$W\leftarrow\gamma_x W-\eta_x\nabla\ell_x(W)$
\citep{sun2024learning,behrouz2025titans,li2026strict}.
The retention gate $\gamma_x$ scales the previous weights, and the step size $\eta_x$ scales the gradient of the inner loss $\ell_x$.
In mini-batch TTT \citep{sun2024learning}, every gradient in a block
$b=(x_1,\dots,x_C)$ uses the same weights $W$ from the start of the block.
We call these \emph{frozen gradients}. We write the block update as
\begin{equation}
 F_b(W)=\Gamma_b\odot W-\sum_{i=1}^{C}c_i(b)\nabla\ell_{x_i}(W).
 \label{eq:frozen}
\end{equation}
Here $\odot$ denotes elementwise multiplication. A scalar gate gives
$\Gamma_b=\prod_i\gamma_{x_i}$, while channel-wise gates scale the channels separately.
We call retention \emph{unit} when all gates equal one. Throughout Sections~\ref{sec:linear}--\ref{sec:readout}, only $W$ passes between blocks. A fixed ordered block determines its keys, values and coefficients, so each repetition applies the same map $F_b$.
In Section~\ref{sec:implementation} we also test a model with a momentum buffer \citep{zhong2026rethinking}.

\paragraph{Write coefficients.}
Freezing the gradients still allows the coefficient $c_i(b)$ to depend on token order.
For example, under scalar decay without momentum, each later gate scales the contribution of an earlier write, giving $c_i(b)=\eta_{x_i}\prod_{k>i}\gamma_{x_k}$ \citep{zhong2026rethinking}.
We call these \emph{suffix weights}. In the counting results, we use \emph{token-local} coefficients $c_i(b)=c(x_i)/C$ and gates $\gamma(x_i)$.
Every occurrence of a symbol then contributes the same write at fixed $W$, so only the token counts matter.
We use \emph{smooth} to mean differentiable with a Lipschitz continuous gradient.

\paragraph{Codes and readouts.}
For a sequence $w$, let $\pi(w)$ be the product of its symbols in a finite group \citep{liu2023transformers,grazzi2025unlocking}.
We apply permutations in input order, so $(12)(13)$ swaps positions 1 and 2 first.
The order of $\pi(b)$ is the smallest positive number of repetitions of $b$ that returns the product to the identity.
For counting modulo $m$, the product is the running sum in $\mathbb Z_m$. The neutral symbol $e$ adds zero, and $a$ adds one. For parity we call $a$ a flip.

We distinguish two requirements at block boundaries, including the empty prefix.
For \emph{prototype tracking}, choose one prototype $u_q$ per group element with minimum separation $D_{\min}=\min_{q\ne r}\|u_q-u_r\|>0$.
A \emph{code of radius $\varepsilon$} requires $\|W(w)-u_{\pi(w)}\|\le\varepsilon$ for every prefix $w$ ending at a block boundary, where $W(w)$ denotes the weights after $w$.
An exact prototype code has radius zero. We call $\varepsilon/D_{\min}$ the relative radius and use $1/8$ as a reference tolerance.
For \emph{exact prediction}, a single readout $h$ must recover the label from $W(w)$ at every boundary. Several states can share a label. For instance, zero and two flips both preserve parity. The readout may assign their successors the same label even if they are far apart, provided it stays correct on every continuation.
When we require \emph{output separation} $D_o>0$, the readout outputs for different labels must be at least $D_o$ apart in Euclidean distance.

Table~\ref{tab:tests} connects each requirement to a test. In a trajectory test, we carry the updated weights into the next block. In a one-step test, we reset to the same weights before trying each continuation. These tests distinguish errors in a single update from errors that arise along a sequence.

\begin{table}[htbp]
\centering
\caption{Tests of state tracking and counting at block boundaries.}
\label{tab:tests}
\small
\begin{tabular}{@{}>{\raggedright\arraybackslash}p{.20\linewidth}>{\raggedright\arraybackslash}p{.335\linewidth}>{\raggedright\arraybackslash}p{.395\linewidth}@{}}
\toprule
Property & Test inputs & Quantity of interest \\
\midrule
Cycle closure &
Repeat two swaps three times without resetting the weights. &
Return distance and separation between states with different labels (Theorem~\ref{thm:block}). \\
Parity tracking &
Apply blocks with zero, one or two flips from each parity. &
Lower bound on the relative prototype radius given the gates (Theorem~\ref{thm:count}). \\
Modular counting &
Vary the modulus and block size. Test each increment count. &
Optimal relative radius at $C=2$ and bounds on the largest feasible block size (Theorems~\ref{thm:optimal} and~\ref{thm:scale}). \\
State complexity &
Enumerate the successors of each reachable state. &
Minimum number of states for an exact readout (Theorem~\ref{thm:cost}). \\
\bottomrule
\end{tabular}
\end{table}

\section{Cycle tracking in linear memories}\label{sec:linear}

We first ask whether a block update can reproduce a cycle of three distinct states. We use a linear predictor $W\in\RR^{d_v\times d_k}$ and the loss
$\tfrac12\norm{Wk-v}^2$ \citep{widrow1960adaptive,schlag2021linear}. A unit key, zero target, unit retention and a step of size two give a Householder reflection \citep{householder1958unitary}. A single reflection can swap two coordinates. A sequence of reflections can therefore track a permutation \citep{grazzi2025unlocking,siems2025deltaproduct,li2026strict}. We take this sequential solution as the reference for the pair of swaps in Figure~\ref{fig:feedback}.

When we freeze the gradients in a block $b$, we get an affine map $F_b(W)=T_b(W)+V_b$, where ${V_b=\sum_t c_t v_t k_t^\top}$ and
\begin{equation}
 T_b(W)=\Gamma_b\odot W-W\sum_{t=1}^C c_t k_t k_t^\top .
 \label{eq:linear-frozen}
\end{equation}
The linear part $T_b$ is self-adjoint under the Frobenius inner product. We impose no additional rank constraint on the sum of the writes. Each real coefficient $c_t$ may depend on the full ordered block. The memory may therefore distinguish the two orders of a pair of swaps. Repeating a fixed block reveals a constraint on how far the states can separate before returning to the starting point.

\begin{theorem}[Separation and return on a repeated block]\label{thm:block}
Let $W_r=F_b^r(W_0)$ for the frozen linear update in~\eqref{eq:linear-frozen}.
For any block $b$ and initial weights,
\begin{equation}
 \norm{W_3-W_0}^2
 =\norm{W_2-W_1}^2+\norm{W_2-W_0}^2+\norm{W_3-W_1}^2 .
 \label{eq:closure}
\end{equation}
Suppose $\pi(b)$ has order $m>2$ and the weights on $b^m$ at every boundary, including the initial one, are within $\varepsilon$ of the correct prototypes. If distinct prototypes have separation at least $D_{\min}$, then
\[
 \frac{\varepsilon}{D_{\min}}\ \ge\
 \begin{cases}
  {\sqrt{3}}/{[2(1+\sqrt{3})]},& m=3,\\
  1/4,&m\ge4 .
 \end{cases}
\]
\end{theorem}

\paragraph{Six-token test for a three-cycle.}
Take $b=(12)(13)$ in input order. The position of the first object at successive boundaries is $1,2,3,1$. The left side of~\eqref{eq:closure} is the squared distance from the final weights to the starting weights. The three distances on the right compare the three different pairs of labels. A memory that returns close to its initial weights must therefore have kept the intermediate states close together. The worst error relative to the prototypes is bounded below by approximately $31.7\%$ of their minimum separation.
To compare the updates on this cycle, we start at the first basis vector. The sequential update visits the other two basis vectors and returns exactly. After each block, summing the frozen writes doubles the distance to the centroid of the three basis vectors, while averaging halves it. Both frozen rules miss the return. The identity also applies to other real coefficients, including different weights for the two token orders.

In this example one object's position distinguishes the three permutations that occur. On general inputs from $S_5$, many permutations put that object in the same position. The position task in Section~\ref{sec:empirical} therefore asks less of the model than tracking the entire permutation. For every $C\ge2$, the transpositions in $S_5$ admit a block of order three or four. Repeating it gives a test using at most $4C$ tokens. More generally, with a neutral symbol and $C\ge2$, a code with relative radius below $1/8$ at all lengths requires the group generated by the alphabet to be an elementary abelian $2$-group (Appendix~\ref{app:linear}).

\paragraph{Trajectory diameter and output separation.}
A readout could still recognize the initial label at $W_3$ even if $W_3$ is far from $W_0$.
To quantify the cost of this strategy, we measure the trajectory diameter, the largest distance between any two states in the segment.

\begin{proposition}[Diameter of a finite trajectory]\label{prop:span}
For $s,k\ge0$ integers and the update of Theorem~\ref{thm:block},
\begin{equation}
 (2k+1)\norm{W_{s+2k+2}-W_{s+2k}}
 \le \norm{W_{s+4k+2}-W_s}.
 \label{eq:span}
\end{equation}
If the two states on the left have different labels and a $\Lambda$-Lipschitz readout separates their outputs by $D_o>0$, with $\Lambda>0$, the diameter of $\{W_s,\ldots,W_{s+4k+2}\}$ is at least $(2k+1)D_o/\Lambda$.
\end{proposition}

On a three-cycle, the correct labels two blocks apart always differ. At fixed output separation and Lipschitz constant, the trajectory diameter must therefore grow at least linearly with the number of repetitions. Even a binary query that checks for a return to the identity cannot maintain a fixed positive output separation on a bounded trajectory if the readout is continuous on the closure of the trajectory (Appendix~\ref{app:linear}).
For a two-cycle, the labels two blocks apart agree, so this test permits a single bit to alternate. We next change the number of flips within a block and ask how a nonlinear memory can encode this simpler task.

\section{Counting with token-local writes}\label{sec:multiplicity}

A nonlinear predictor need not induce the affine map in Section~\ref{sec:linear}.
We can still compare blocks that start at the same $W$ and differ in how many times a symbol occurs.
Let $F_j(W)$ be the next state after $j$ copies of a generator $a$ and $C-j$ neutral symbols $e$.
With token-local writes and gates, the order of these tokens does not matter.
For parity, zero and two flips preserve the label, while one flip changes it.
We therefore ask how far $F_1(W)$ can lie from the midpoint of $F_0(W)$ and $F_2(W)$.
The second difference below measures twice this displacement, directed from $F_1(W)$ to the midpoint.
Only the retention gates determine the coefficient of $W$, even for nonlinear losses.

\begin{theorem}[Second differences in the increment count]\label{thm:count}
Consider~\eqref{eq:frozen} with $C\ge2$, token-local coefficients and gates, scalar
retentions in $[-1,1]$, and arbitrary differentiable inner losses. For $1\le j<C$,
\begin{gather}
 F_{j-1}(W)+F_{j+1}(W)-2F_j(W)=\theta_j W, \label{eq:theta}\\
 \theta_j=\gamma_a^{j-1}\gamma_e^{C-j-1}(\gamma_a-\gamma_e)^2 .\nonumber
\end{gather}
Set $\theta=\theta_1=\gamma_e^{C-2}(\gamma_a-\gamma_e)^2$.
A parity code with radius $\varepsilon$ requires
\begin{equation}
  (4-\theta)D_{\min}\le2(4+|\theta|)\varepsilon .
  \label{eq:parity}
\end{equation}
For a generator of order $m=3$ or $4$, the prototype radius satisfies,
respectively,
\[
 \frac{\varepsilon}{D_{\min}}\ge\frac{3}{2\sqrt{37}}
 \quad\text{or}\quad
 \frac{\varepsilon}{D_{\min}}\ge\frac1{2\sqrt5}.
\]
For each of these orders, including parity at $m=2$, the bounds use
prefixes of at most $m$ blocks.
\end{theorem}

\paragraph{Retention constraints for parity.}
For $\gamma_e,\gamma_a\in[0,1]$, $0\le\theta\le1$ and every parity code has
$\varepsilon\ge .3D_{\min}$. This restriction holds at any write step size,
including the one that implements a reflection in a sequential layer.
It also holds for an MLP with arbitrary differentiable inner losses.
Changing the step size alone cannot remove this restriction, but allowing the retention to change sign can.
An exact two-state parity code requires $\theta=4$, and signed gates
can attain this value for every $C\ge2$. A relative radius $\varepsilon/D_{\min}<1/8$ requires $\theta>2.4$. This threshold concerns the spread of states around the two prototypes. A readout can assign the correct label even to distant states. In Section~\ref{sec:empirical}, we compute $\theta$ from the learned gates and test how well it predicts parity accuracy on held-out sequences.

\paragraph{Independent bits and larger moduli.}
With a neutral symbol and a scalar retention gate shared across coordinates, every nonidentity generator acts as $W\mapsto-W$ in an exact prototype code. Such a code can track one
bit. It cannot toggle two bits independently. Separate signed retention
channels can track the bits independently, a distinction tested by the
task with two independent parity bits in Table~\ref{tab:gates}. For a single generator of order
larger than two, even signed scalar gates cannot give an exact code.
Theorem~\ref{thm:count} also excludes codes with
$\varepsilon<D_{\min}/8$ for orders three and four. If retention is fixed
at one and $2\le m\le C$, the stronger bound
$\varepsilon\ge D_{\min}/(2+2/m)$ holds. In Section~\ref{sec:prototype} we let the modulus grow and
determine how the best achievable error changes.
Appendix~\ref{app:count} proves the counting identity and the bounds.

\paragraph{Order-dependent coefficients.}
A suffix-weighted rule changes an earlier token's coefficient when a
later token changes \citep{zhong2026rethinking}. The token-local identity need not hold for such a
rule. For the linear update in~\eqref{eq:linear-frozen} with $C\ge2$, assume that each symbol has a fixed key $k_a$ or $k_e$ across positions and blocks. We use the ordered blocks $b_j=a^j e^{C-j}$ for $j=0,1,2$. Let $A_j,E_j$ be the sums of
the coefficients on the flip and neutral tokens in $b_j$.
\begin{proposition}[Order-dependent write coefficients]\label{prop:schedule}
Suppose $A_j,E_j\ge0$, $A_1\le A_2$, $E_1\le E_0$, and every entry of
the block retention is in $[0,1]$. Set $L_{\rm op}=\max_{j=0,1,2}\|T_{b_j}\|_{\rm op}$.
A parity code must satisfy $\varepsilon(1+L_{\rm op})\ge D_{\min}/6$.
\end{proposition}
The unnormalized suffix schedule in Section~\ref{sec:setup} meets these
conditions when step sizes are nonnegative and retentions lie in $(0,1]$.
Even these order-dependent coefficients cannot yield an exact parity code. The quantitative bound is
strongest when none of the three block maps amplifies changes in the
incoming weights by a large factor. Appendix~\ref{app:schedule} proves
the proposition.

\paragraph{Position-dependent keys.}
A position-dependent key can distinguish two slots occupied by the same
symbol. To test such a memory, fix the incoming weights and replace a neutral symbol by a flip independently at two positions. This gives four blocks with all other tokens fixed. Suppose each write
depends on its own position, its token and the fixed weights. With unit
retention, a single affine threshold on the successor weights must
misclassify at least one of the four parity labels. Thus even allowing
a distinct weight configuration for each block leaves a restriction on
the readout. Appendix~\ref{app:slots} gives the geometric argument and
the mixed-difference identity when
retentions also depend on the slot.

\section{Optimal prototype error and block size}\label{sec:prototype}

We return to a single layer with frozen gradients, unit retention, token-local additive writes and no momentum. For a block of $C$ tokens from $\{e,a\}$, the second difference in~\eqref{eq:theta} vanishes. At fixed incoming weights, replacing $e$ by $a$ always shifts the successor by the same vector, yet the labels wrap around after $m$ increments. We study how closely this line of successors can track one prototype per residue at $C=2$ and how large $C$ can be at a fixed tolerance. Section~\ref{sec:readout} allows several states per label. For $m\ge3$, let $\rho_*(C,m)$ be the infimum of $\varepsilon/D_{\min}$ over all such memories, initial weights and sets of $m$ separated prototypes satisfying the radius bound at every block boundary, including the empty prefix. We work in real arithmetic with arbitrary finite dimension and differentiable token losses.

\begin{theorem}[Optimal error for two-token blocks]\label{thm:optimal}
For every $m\ge3$,
\[
  \rho_*(2,m)=\tfrac12\sin(\pi/m).
\]
A two-dimensional memory attains this value with inner losses that are bounded below and have globally Lipschitz gradients.
\end{theorem}

\begin{figure}[htbp]
\centering
\includegraphics[width=.98\linewidth]{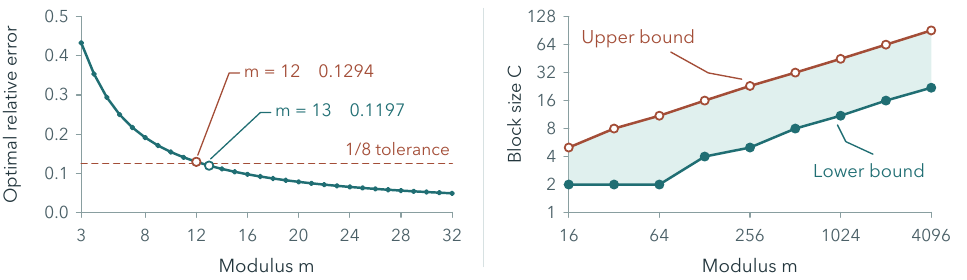}
\caption{Optimal relative error at $C=2$ (left) and bounds on the largest block size at $10\%$ relative error (right). Both assume unit retention.}
\label{fig:geometry}
\end{figure}

At block size two, the optimal error relative to prototype separation
decreases as the number of residues increases. For the strict tolerance
$\varepsilon<D_{\min}/8$, the cutoff falls between $m=12$ and $m=13$.
The optimal ratios are $.1294$ and $.1197$, respectively
(Figure~\ref{fig:geometry}, left). At fixed $D_{\min}$, the diameter of the
prototypes in the attaining construction grows linearly with $m$.
The losses can depend on $m$ and are generally nonconvex.
At block size one, an exact code exists for every modulus.

Longer blocks impose a different cost. For a fixed tolerance
$0<\tau<1/2$, let $C_\tau(m)$ be the largest integer block size for which
some memory actually achieves $\varepsilon/D_{\min}\le\tau$. Block size
one is always included. The lower bound on error rules out block sizes, while the upper bound certifies feasible ones.

\begin{theorem}[Block size at fixed prototype error]\label{thm:scale}
For $m\ge3$, $C\ge2$ and $0<\tau<1/2$, set $q=\lfloor C/2\rfloor$,
$N=\lceil(m-1)/q\rceil$, and define
\begin{align*}
 L_{C,m}&=\max\left\{\tfrac12\sin(\pi/m),\,\frac{C}{2C+2+8N}\right\},\\
 U_{C,m}&=\frac{\pi^2 C^2}{4m^2\sin(\pi/m)} .
\end{align*}
Every code has relative radius at least $L_{C,m}$. If
$U_{C,m}\le\tau$, a two-dimensional smooth memory attains a relative
radius at most $\tau$. Consequently, for every fixed $0<\tau<1/2$,
\[
  C_\tau(m)=\Theta_\tau(\sqrt m)\qquad(m\to\infty).
\]
\end{theorem}

At fixed relative error, the largest feasible block size grows on the order of $\sqrt m$. The right panel of Figure~\ref{fig:geometry} shows the certified interval for
$C_\tau(m)$ at $\tau=.10$. Its lower endpoint is feasible and sizes above
its upper endpoint are excluded. For example, at $m=256$ we can use
blocks of five tokens, while no block of more than 23 tokens can meet
this tolerance. The bounds leave the intermediate sizes open. Appendix~\ref{app:geometry} gives the
proofs, losses and integer bounds.

\paragraph{Frequency requirements for the increment loss.}
Theorem~\ref{thm:optimal} allows the loss to depend on the modulus.
To test how much this freedom matters, we fix the regular polygon used
in the attaining code and look at one update from each vertex.
Write $\alpha=2\pi/m$, $u(t)=(\cos t,\sin t)$, $u_r=u(r\alpha)$ and
$D_{\min}=2\sin(\alpha/2)$. For $C=2$ define the relative one-step error
\[
 E_m=\max_{0\le r<m,\,0\le j\le2}
       \frac{\|F_j(u_r)-u_{r+j}\|}{D_{\min}},
\]
where $r$ and $j$ are integers. To measure $E_m$, we reset to a vertex before each update. The radius in Theorem~\ref{thm:optimal} instead covers all states reached from the initial weights. A trajectory may visit points off the polygon and may never land exactly on some vertices. Thus a one-step test and a test over histories answer different questions.

\begin{proposition}[One-step error on a regular polygon]\label{prop:polygon}
Let $m\ge8$ and assume unit retention in two dimensions. Use a unit step along the negative mean frozen gradient. Among quadratic token losses, the minimum
of $E_m$ is
\[
 B_m=\frac{\sin(2\alpha)}{2\sin(\alpha/2)} .
\]
For any continuously differentiable losses, achieving $E_m<B_m$
requires the function $t\mapsto\ell_a(u(t))$ to have a nonzero Fourier
coefficient at some nonzero integer multiple of $m$.
\end{proposition}

The best quadratic error approaches two prototype spacings as $m$ grows,
whereas the optimal smooth construction has relative error tending to zero.
The frequency condition concerns the loss restricted to the circle.
A nonlinear network can generate such harmonics even from raw coordinates.
In Section~\ref{sec:polygon-test} we compare training with raw coordinates and with random Fourier features \citep{rahimi2007random,tancik2020fourier}, using $B_m$ as the benchmark. Appendix~\ref{app:geometry}
gives the proof.

\section{State complexity of exact modular counting}
\label{sec:readout}

\begin{figure}[htbp]
\centering
\includegraphics[width=5.6in]{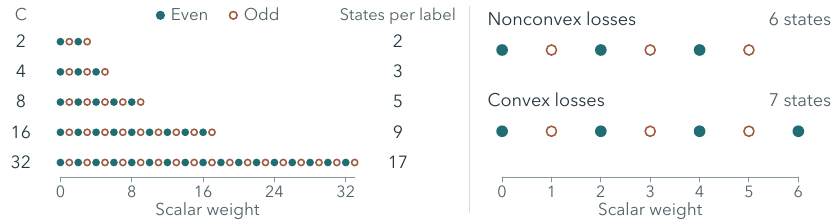}
\caption{Reachable weights of exact parity counters for even block sizes (left) and $C=5$ (right).}
\label{fig:representatives}
\end{figure}

We now drop the radius constraint and require a fixed readout to predict the correct residue at every boundary.
The cost of exact prediction is the number of distinct reachable states, including the initial state. This count can grow even for a single scalar weight.
At $C=4$ in Figure~\ref{fig:representatives} (left), even counts give weights
$0,2,4$ and odd counts give $1,3,5$. From any of these six weights,
the counter reports the correct parity on every continuation.

We use unit retention, token-local additive writes and no carried momentum.
From an incoming state $W$, let $F_j(W)$ be the successor for a block
with $j$ increments and $C-j$ neutral tokens. These successors satisfy
\begin{equation}
 F_j(W)=U(W)+jV(W),\qquad 0\le j\le C .
 \label{eq:readout-line}
\end{equation}
Both $U$ and $V$ may be nonlinear in $W$. Exact prediction requires a single function $h$ with $h(W_0)=0$ and $h(F_j(W))\equiv h(W)+j\pmod m$ for every reachable $W$ and every $j$.
Thus two states with the same label must give the same sequence of answers on any common continuation.

\begin{theorem}[Minimum number of reachable states]\label{thm:cost}
Fix $C,m\ge2$. Among memories satisfying \eqref{eq:readout-line} at every
reachable state and computing the residue modulo $m$ exactly, the minimum
number of distinct reachable weights is
\[
 N_{\min}(C,m)=
 \begin{cases}
 C+1,&m=2\text{ and }C\text{ is odd},\\
 C+m,&\text{otherwise}.
 \end{cases}
\]
Scalar memories with bounded-below losses and Lipschitz gradients attain
these minima. If the update takes a positive step along the negative mean
frozen gradient of convex losses, the minimum is $C+m$ for every $C,m$.
Scalar convex losses with Lipschitz gradients attain this minimum.
\end{theorem}

The only difference between the two minima occurs for parity with odd $C\ge3$.
Figure~\ref{fig:representatives} (right) illustrates the exception at $C=5$. The six-state counter reverses direction with parity.
As the flip count increases, the successor moves right from an even start
and left from an odd start. The convex counter needs a seventh weight. At $C=32$, both loss classes need
at least $34$ weights in total, and $17$ of each parity suffice. In each
example the number of weights depends on block size and stays fixed over
arbitrarily long sequences.

\paragraph{State diameter and output separation.} Theorem~\ref{thm:cost} only requires correct labels. Now let
the readout be $\Lambda$-Lipschitz, $\Lambda>0$, with outputs for different
labels at least $D_o>0$ apart. For a bounded reachable set $\mathcal R$,
\begin{equation}
 \operatorname{diam}(\mathcal R)\,\Lambda \;\ge\; C D_o .
 \label{eq:readout-diam}
\end{equation}
Each residue has at least $1+\lfloor C/m\rfloor$ representatives at
pairwise distance at least $mD_o/\Lambda$. At fixed $m$, $D_o$ and $\Lambda$, increasing $C$ forces even states with the same label to occupy a wider region. Appendix~\ref{app:readout}
gives the proofs and constructions. In Section~\ref{sec:decoder-test},
we train readouts on the three counters in Figure~\ref{fig:representatives}
to test how easily they can learn the labels of these weights.

\section{Experiments}
\label{sec:empirical}

We examine how the update rule, the representation of each state and the readout affect counting. First, we change where the layer evaluates the gradient and check whether a learned cycle survives. Next, we examine the weights directly, testing the retention gates and measuring the error of individual transitions. Finally, we fix an exact counter and train only the readout. This last test isolates errors in predicting the label from errors in updating the memory.
Table~\ref{tab:tests} summarizes the theoretical quantities. Appendix~\ref{app:numerical} gives numerical checks of the bounds and constructions.

\subsection{Cycle closure in linear memories}\label{sec:trained-linear}

\paragraph{Return and separation.}
We start with the six-token test in Theorem~\ref{thm:block}. With unit
retention and $W_0=e_1$, we repeat the swaps $(12),(13)$ three times. An exact
three-cycle visits three distinct weights and returns to the first.
We call the sum and the arithmetic mean of the two gradient steps at $W$ the \emph{frozen sum} and \emph{frozen mean}, respectively. For both, Equation~\eqref{eq:closure} equates the last
column of Table~\ref{tab:swaps} with the sum of the preceding three.
The sequential rule returns exactly. With the same keys and write
coefficients, the frozen sum misses the return. Averaging the frozen
writes reduces the return error, but also brings the intermediate
states closer together. A small return error alone can therefore
hide a loss of separation.

\begin{table}[htbp]
\centering
\caption{Squared distances after repeated swaps from $W_0=e_1$, with $d_{ij}=\|W_i-W_j\|$.}
\label{tab:swaps}
\small
\begin{tabular}{@{}lccccc@{}}
\toprule
Update rule & Write coefficients & $d_{12}^2$ & $d_{02}^2$ & $d_{13}^2$ & $d_{03}^2$ \\
\midrule
Sequential  & $(2,2)$ & $2$ & $2$ & $2$ & $0$ \\
Frozen sum  & $(2,2)$ & $24$ & $6$ & $24$ & $54$ \\
Frozen mean & $(1,1)$ & $3/8$ & $3/8$ & $3/32$ & $27/32$ \\
\bottomrule
\end{tabular}
\end{table}

\paragraph{Tasks and labels.}
We train one linear memory layer on two state-tracking tasks \citep{liu2023transformers,grazzi2025unlocking}.
We predict the parity of the number of flips or track the position of one object as we apply transpositions from the symmetric group $S_5$. Chance accuracies are
$.50$ and $.20$, respectively. We use $L$ for sequence length in tokens. In these comparisons we score predictions at every token position. Every rule gives the readout the block-start weights and the current token, even when the memory updates after each token. With \emph{block-start}
labels, every token in a block has the same target, the state immediately
before the block. With \emph{current-prefix} labels, the target is
the state after the current token. For example, starting from even
parity, a flip followed by a neutral token gives two even targets
under the first rule and two odd targets under the second. We begin with block-start labels to isolate what
the memory carries between blocks. Appendix Table~\ref{tab:training-protocol}
gives the training settings.

\paragraph{Matched write coefficients.}
We adapt the gated delta rule \citep{yang2025gated} to one linear layer
with positive retention and a write step of $1.98$. We compute the
prediction error before decay, as in the decoupled update of
\citet[Remark~1]{li2026strict}.
For two tokens, the second retention $\gamma_2$ scales the first write,
so the sequential coefficients are $1.98\gamma_2$ and $1.98$.
With decay, the frozen sum and mean use these same relative weights.
The sum keeps both coefficients and changes only where we evaluate the second gradient. The mean also divides both coefficients by $1+\gamma_2$. Comparing the two frozen rules isolates the total weight on the gradients.

\paragraph{Replay with fixed parameters.}
We first change the update rule at evaluation time. In each of five
sequentially trained $S_5$ models, we fix the keys, values, gates and
readout. We process a beginning-of-sequence token and the swap $(12)$ to set $W_0$
as in training. We then repeat the pair of
swaps three times, carrying each rule's own weights between blocks.
The ratio $d_{03}/d_{12}$ compares the return error with the separation
of the two intermediate states. For $d_{12}>0$, Equation~\eqref{eq:closure}
requires this ratio to be at least one under either frozen rule.

We check the predicted labels at all four boundaries to see whether the readout still predicts the cycle when the weights fail to return. All five sequential models predicted the cycle, with a mean ratio of $.046$ (Table~\ref{tab:replay}). Under both frozen rules, the labels alternated and the measured distances satisfied~\eqref{eq:closure}. We then extended the replay to 34 blocks to check the diameter bound in Proposition~\ref{prop:span}. Both frozen rules satisfied the bound, but the frozen sum produced a much larger trajectory diameter than the frozen mean (Appendix~\ref{app:replay}).

\begin{table}[htbp]
\centering
\caption{Swap replay in five $S_5$ models. $d_{03}/d_{12}$ (mean $\pm$ sample SD) and maximum relative residual of~\eqref{eq:closure}.}
\label{tab:replay}
\small
\begin{tabular}{@{}llcc@{}}
\toprule
Update rule & Boundary predictions & $d_{03}/d_{12}$ & Max. relative residual \\
\midrule
Sequential & Correct cycle in all five models & $.046\pm.006$ & $\approx 1.0$ \\
Frozen sum & Alternating labels & $1.485\pm.001$ & $\le5.1\times10^{-16}$ \\
Frozen mean & Alternating labels & $1.671\pm.091$ & $\le5.7\times10^{-16}$ \\
\bottomrule
\end{tabular}
\end{table}

\paragraph{Training each rule separately.}
The replay holds the trained parameters fixed. To test whether training can compensate for freezing the gradients, we train each rule separately on parity and $S_5$ position tracking with block-start labels at $L=128$. Across rules, we match initialization, training data
and readout architecture within each of five paired seeds.
We evaluate the trained models at the training length and on longer sequences of $512$ and $4096$ tokens. Both frozen rules remained near chance on both tasks, even at the training length. The sequential models solved both tasks at that length. On longer sequences, their accuracy declined more sharply on $S_5$ position tracking than on parity (Table~\ref{tab:matched}).

\begin{table}[htbp]
\centering
\caption{Accuracy with block-start labels at $C=2$ (mean $\pm$ sample SD over five paired seeds).}
\label{tab:matched}
\small
\setlength{\tabcolsep}{4pt}
\begin{tabular}{@{}llcccc@{}}
\toprule
 & & & \multicolumn{3}{c}{Test accuracy} \\
\cmidrule(l){4-6}
Task & Update rule & Training accuracy & $L=128$ & $L=512$ & $L=4096$ \\
\midrule
Parity & Sequential & $1.000\sd{.000}$ & $1.000\sd{.000}$ & $.994\sd{.008}$ & $.574\sd{.015}$ \\
Parity & Frozen sum & $.502\sd{.004}$ & $.500\sd{.004}$ & $.500\sd{.004}$ & $.500\sd{.003}$ \\
Parity & Frozen mean & $.511\sd{.005}$ & $.508\sd{.004}$ & $.502\sd{.004}$ & $.501\sd{.002}$ \\
$S_5$ position tracking & Sequential & $1.000\sd{.000}$ & $1.000\sd{.000}$ & $.696\sd{.026}$ & $.262\sd{.004}$ \\
$S_5$ position tracking & Frozen sum & $.229\sd{.018}$ & $.234\sd{.004}$ & $.208\sd{.002}$ & $.200\sd{.001}$ \\
$S_5$ position tracking & Frozen mean & $.232\sd{.021}$ & $.238\sd{.008}$ & $.211\sd{.003}$ & $.201\sd{.001}$ \\
\bottomrule
\end{tabular}
\end{table}

\begin{figure}[!htbp]
\centering
\includegraphics[width=.97\linewidth]{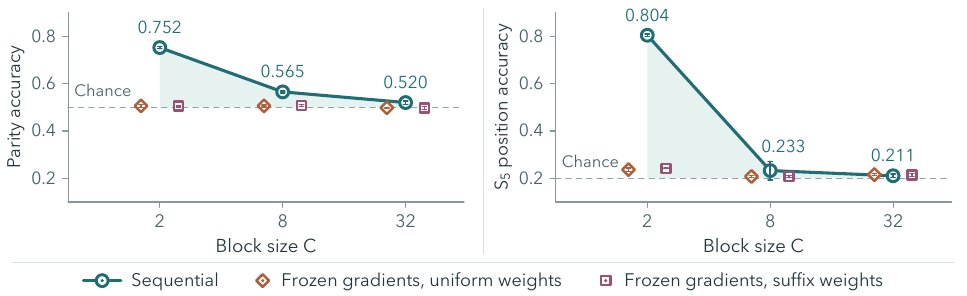}
\caption{Training accuracy with current-prefix labels for parity (left) and $S_5$ position tracking (right), mean $\pm$ SD over three seeds.}
\label{fig:schedules}
\end{figure}

\paragraph{Prediction after each token.}
We now predict the state after each token from that token and the block-start weights. At the second position, the readout misses the first token, which also affects the target. We test whether giving later writes more weight helps. For frozen gradients we compare uniform weights, as in LaCT with equal steps \citep{zhang2025lact}, with suffix weights from E$^2$-TTT without momentum \citep{zhong2026rethinking}. We normalize both sets to sum to one. All models use positive retention and a write step of $1.98$, applied per token in the sequential control. All runs solved both tasks at $C=1$. At $C=2$, both weighting schemes performed similarly, well below the sequential control (Figure~\ref{fig:schedules}). At $C=32$, the gap nearly vanished as the control approached chance (Appendix Table~\ref{tab:longschedules}).

\subsection{Retention gates and parity representations}\label{sec:trained-parity}

\paragraph{One bit and two independent bits.}
We now allow retention to change sign. Section~\ref{sec:multiplicity}
predicts that a signed scalar gate can encode one parity bit but cannot independently toggle two bits in an exact prototype code. We test the effect of gate sharing on prediction accuracy using block-start labels. For two bits \citep{liu2023transformers}, $a$ and $b$ toggle separate
bits and $e$ changes neither. We require both predictions to be correct, so chance
accuracy is $.25$.

In the models with frozen gradients, we average the token-local writes. Each symbol has either one scalar retention gate for all value channels or a separate gate for each channel. We learn positive gates in $(0,1)$ or signed gates in $(-1,1)$, with the same parameter count for the two sign choices. The learned write gates take values in $[0,2]$ \citep{grazzi2025unlocking}. The sequential control uses the same targets. Dashes in Table~\ref{tab:gates} mark unreported results.

At $C=2$, a shared signed gate solved parity but predicted both bits correctly
only half the time. Tracking one bit and guessing
the other would give this accuracy, as in the partial solutions studied
by \citet{zhang2026cosets}. Separate positive gates helped little. Separate signed
gates solved both bits in all runs at $C=2,8$. All variants with frozen gradients stayed
near chance on $S_5$. The sequential control solved all three tasks at
$C=2$ (Appendix~\ref{app:replay}).

\begin{table}[htbp]
\centering
\caption{Training accuracy with block-start labels ($C=2$, mean $\pm$ SD over three seeds).}
\label{tab:gates}
\small
\setlength{\tabcolsep}{4.5pt}
\begin{tabular}{@{}llccc@{}}
\toprule
Update rule & Retention gate & Parity & Two parity bits & $S_5$ position tracking \\
\midrule
Frozen gradients & Positive, scalar      & $.543\sd{.005}$ & $.283\sd{.012}$ & $.225\sd{.009}$ \\
Frozen gradients & Positive, channel-wise & --- & $.328\sd{.007}$ & --- \\
Frozen gradients & Signed, scalar        & $1.000\sd{.000}$ & $.506\sd{.003}$ & $.225\sd{.007}$ \\
Frozen gradients & Signed, channel-wise   & --- & $1.000\sd{.000}$ & $.228\sd{.003}$ \\
Sequential control & --- & $1.000\sd{.000}$ & $1.000\sd{.000}$ & $1.000\sd{.000}$ \\
\bottomrule
\end{tabular}
\end{table}

\paragraph{Retention in nonlinear memories.}
Theorem~\ref{thm:count} also applies to nonlinear inner losses.
An exact two-state parity code requires
$\theta=\gamma_e^{C-2}(\gamma_a-\gamma_e)^2=4$. We test whether training for accuracy brings $\theta$ close to four. We use a variant of TTT-MLP \citep{sun2024learning} with GELU
\citep{hendrycks2016gelu} and layer normalization \citep{ba2016layernorm}.
At each $C\in\{2,8\}$ we train five models per retention type (unit,
positive or signed) with block-start labels at $L=64$. We count a run as successful if accuracy across all token positions reaches
$95\%$ at $L=128$, twice the training length. We keep this grouping fixed when evaluating longer sequences.

\begin{figure}[htbp]
\centering
\includegraphics[width=.97\linewidth]{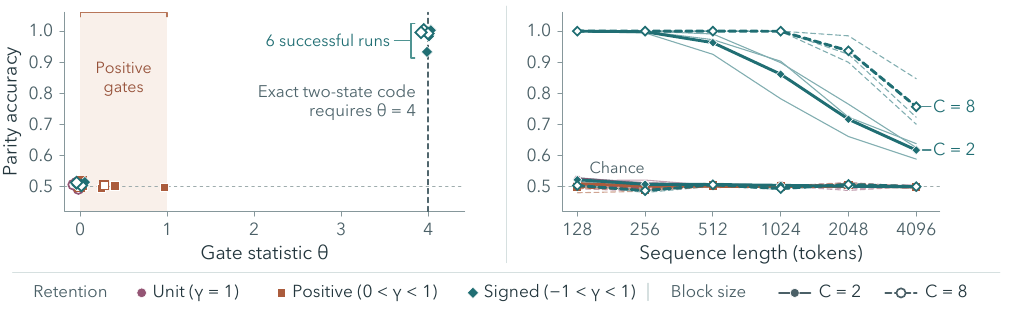}
\caption{Parity accuracy versus $\theta$ at $L=512$ (left) and versus sequence length (right). Thin and thick lines show runs and group means. Shading marks $0\le\theta\le1$.}
\label{fig:mlp}
\end{figure}

Only models with signed retention met the threshold, three of five at each block size. All six models learned retention gates of opposite signs and reached $3.950\le\theta\le3.985$. The other four signed models learned gates of the same sign. All 24 unsuccessful runs had $\theta\le1$ (Figure~\ref{fig:mlp}, left). Among successful runs, accuracy stayed near perfect through $L=1024$ at $C=8$ but declined earlier at $C=2$. By $L=4096$, accuracy had fallen in both groups (Figure~\ref{fig:mlp}, right, and Appendix Table~\ref{tab:mlpgates}).

\paragraph{Gate sign reversals.}
We reverse the sign of the retention gate for $e$ or $a$ while keeping the gate magnitudes, write parameters and readout fixed. Either reversal reduced accuracy to near chance in all six successful models. Reversing both signs preserves the update on blocks of data tokens because $C$ is even and the writes are token-local. The first block contains a beginning-of-sequence (BOS) token and only $C-1$ data symbols, so its retention changes sign. All three successful $C=8$ models fell to zero accuracy, while all three successful $C=2$ models retained perfect accuracy. Reversing the BOS gate as well restored the original accuracy in all ten models with signed retention (Appendix Table~\ref{tab:signs}).

\paragraph{Separation of parity states.}
\citet{chung2026error} relate errors in affine trackers to within-class
spread and between-class separation. We ask whether the nonlinear models with $\theta$ near four
form tight clusters for each parity. Using the original seeds, we repeated the ten runs with signed retention to record the weights. For each model, we estimated the even and odd mean
weights on a separate sample at $L=128$ and fixed their distance $D$. On fresh sequences we measured the minimum cross-class distance in units of $D$. Here we score the readout only at the same block boundaries, whereas Figure~\ref{fig:mlp} scores every position.

\begin{figure}[htbp]
\centering
\includegraphics[width=.98\linewidth]{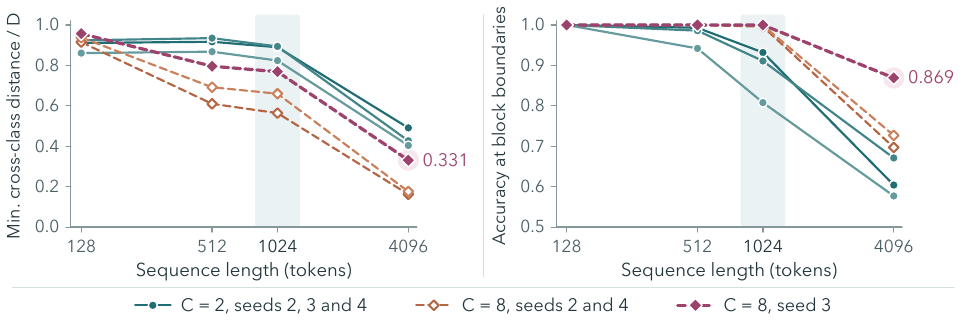}
\caption{Minimum cross-class distance in units of $D$ (left) and accuracy at the same boundaries (right). Each line tracks one of six successful models. Shading marks $L=1024$.}
\label{fig:parity-geometry}
\end{figure}

Within each of the six successful models, both separation and accuracy
fell between $L=128$ and $L=4096$ (Figure~\ref{fig:parity-geometry}).
Across models, however, greater separation did not always correspond to higher accuracy.
At $L=1024$, every successful $C=8$ model had a smaller minimum
distance yet higher accuracy than every successful $C=2$ model. States with the same parity could also lie far apart. In the
successful $C=2$ runs, the within-class diameters ranged from $1.15D$ to $1.96D$.

\paragraph{One-step error at the class means.}
We apply blocks with zero, one or two flips to each class mean and measure the maximum distance $\delta$ to the target mean over the six transitions. Five of the six successful models had $\delta<D/8$ (Appendix Table~\ref{tab:individual}). All three successful $C=2$ models passed, but their within-class diameters rule out a radius of $D/8$ around the means. The code in Theorem~\ref{thm:count} must cover every history, even when an update starts away from the mean. The only successful model to miss the one-step tolerance was seed 3 at $C=8$ (filled diamonds in Figure~\ref{fig:parity-geometry}). Its error was $.306D$, but its accuracy at $L=4096$ was the highest
of the six ($.869$).

\subsection{Prototype error with learned losses}\label{sec:polygon-test}

\paragraph{Direct optimization of prototype transitions.}
To isolate the update from the readout, we fit the update directly to the target prototypes. From each prototype we apply
two-token blocks with zero, one or two increments and measure the
maximum distance to the target in units of $D_{\min}$. We reset to the prototype before each trial, so this test excludes accumulated error. We compare
small MLPs under frozen and sequential updates with unrestricted
affine maps (Appendix~\ref{app:loss-experiments}).

\begin{figure}[!htbp]
\centering
\includegraphics[width=.96\linewidth]{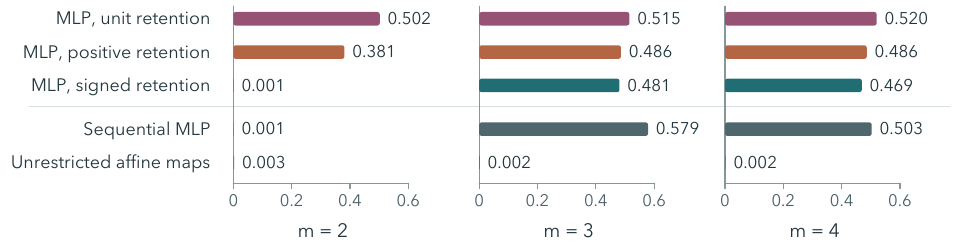}
\caption{Lowest relative one-step errors at $C=2$ for $m=2,3,4$ (left to right). The first three rows use MLPs with frozen gradients.}
\label{fig:direct}
\end{figure}

For parity, the best MLPs with frozen gradients approached the lower bounds on relative one-step error
of $1/2$ for unit retention and $3/8$ for positive retention
(Appendix~\ref{app:prototype-error}). Signed retention nearly eliminated
the error (Figure~\ref{fig:direct}). These bounds apply to updates from the exact prototypes. The smaller $3/10$ bound in Section~\ref{sec:multiplicity} allows the incoming state to differ from its prototype.
At moduli three and four, Theorem~\ref{thm:count} excludes exact codes for models with frozen gradients and scalar retention gates. The small sequential MLP also had large errors. Only the unrestricted affine maps fit both cycles closely in this search. They are affine in the incoming weights but need not depend affinely on the increment count as in~\eqref{eq:readout-line}.

\paragraph{One-step error at moduli 12 and 13.}
At $C=2$ with unit retention, the optimal relative radius is just above $1/8$ at $m=12$ and just below it at $m=13$ (Theorem~\ref{thm:optimal}). We compare our explicit construction with two learned losses on the same regular polygon. In all three cases, we subtract the mean frozen gradient from the incoming weights.
In each learned model we fit a separate loss $\ell_x(W)=\|W\|^2/2+f_x(W)$ for each symbol $x$. Across five paired seeds, the $\tanh$ MLP $f_x$ takes either raw coordinates or random Fourier features \citep{rahimi2007random,tancik2020fourier}.
For each loss we compute the maximum relative one-step error $E_m$ over all $3m$ transitions from the vertices. We then measure counting accuracy on sequences starting at residue zero, without resetting the weights.

\begin{table}[htbp]
\centering
\caption{One-step error and counting accuracy at $C=2$. For learned losses, we report means over five seeds and the sample SD of $E_m$.}
\label{tab:polygon-fit}
\small
\setlength{\tabcolsep}{4pt}
\begin{tabular}{@{}clcccc@{}}
\toprule
 & & & \multicolumn{3}{c}{Counting accuracy $\uparrow$} \\
\cmidrule(l){4-6}
$m$ & Loss parameterization & $E_m\downarrow$ & $L=128$ & $L=512$ & $L=4096$ \\
\midrule
12 & Our construction (Theorem~\ref{thm:optimal}) & \textbf{.1294} & \textbf{1.000} & \textbf{1.000} & \textbf{1.000} \\
12 & Quadratic + $\tanh$ MLP (raw coordinates) & $1.6875\sd{.0032}$ & .086 & .085 & .084 \\
12 & Quadratic + $\tanh$ MLP (random Fourier features) & $.1817\sd{.0028}$ & \textbf{1.000} & \textbf{1.000} & \textbf{1.000} \\
13 & Our construction (Theorem~\ref{thm:optimal}) & \textbf{.1197} & \textbf{1.000} & \textbf{1.000} & \textbf{1.000} \\
13 & Quadratic + $\tanh$ MLP (raw coordinates) & $1.7322\sd{.0027}$ & .078 & .078 & .077 \\
13 & Quadratic + $\tanh$ MLP (random Fourier features) & $.1692\sd{.0033}$ & \textbf{1.000} & \textbf{1.000} & \textbf{1.000} \\
\bottomrule
\end{tabular}
\end{table}

With raw coordinates, accuracy stayed near chance and the mean $E_m$ was within $1\%$ of the quadratic optimum $B_m$. With random Fourier features, all five models had $E_m<B_m$ at each modulus. By Proposition~\ref{prop:polygon}, the increment loss on the circle must then contain a harmonic at a nonzero multiple of $m$.
Our construction and all five models with Fourier features counted correctly on every test sequence up to $4096$ tokens (Table~\ref{tab:polygon-fit}). Despite this tie in accuracy, our construction achieved a one-step error about $29\%$ below the mean for those models at each modulus. Only our construction met the $1/8$ tolerance on every transition from a vertex at $m=13$, and no method met it at $m=12$. The error gap persisted over $4096$ tokens without resets (Appendix~\ref{app:loss-experiments}).

\subsection{Learned readouts for exact counters}\label{sec:decoder-test}

\paragraph{Fixed scalar memories.}
Our exact scalar parity counters from Theorem~\ref{thm:cost} assign several weights to each label. We test whether a readout can learn these groups on
the three fixed counters in Figure~\ref{fig:representatives}. Two visit the
same six integers under different update rules. The convex counter at
$C=5$ visits seven. From every reachable weight, zero, one and two flips give alternating
labels at three equally spaced points. A classifier that thresholds an affine score must misclassify
at least one state in each triple (Appendix~\ref{app:readout}).

\begin{figure}[!htbp]
\centering
\includegraphics[width=.98\linewidth]{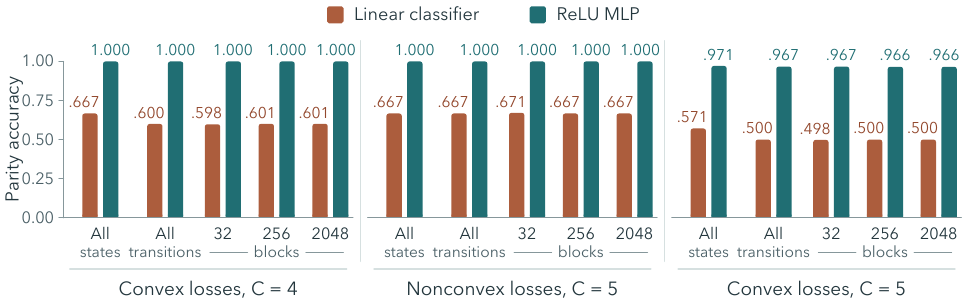}
\caption{Mean parity accuracy over five seeds for six-state (left, middle) and seven-state (right) counters.}
\label{fig:decode}
\end{figure}

We train either a linear classifier or an MLP with 16 ReLU hidden units \citep{nair2010rectified}
on equally weighted states. Figure~\ref{fig:decode} reports three tests. We score each state once, then each pair of starting state and flip count once. This second test weights states by their number of incoming transitions. We also evaluate sequences of up to $2048$ blocks.
The linear classifiers made errors on all three counters. The MLP labeled every reachable weight
correctly in all five runs for each six-state counter and in four
of five runs for the seven-state counter. For a fixed exact counter,
correct labels on every reachable weight guarantee correct predictions
on every continuation.

\paragraph{Joint training.}
We next train the memory and readout together, varying block size ($4$ or $5$),
loss (convex or unrestricted) and readout (linear classifier or ReLU MLP). All 24 runs from random
initialization stayed near chance. With the convex counter as the initialization target and a ReLU MLP as the readout, we observed seven weight clusters near the predicted integers at $C=5$. The model counted correctly through $1024$ blocks. At $C=4$, we observed six clusters, but the model missed some labels (Appendix Table~\ref{tab:joint}). The same readout architecture classified all six states correctly when we held the counter fixed.

\section{Row normalization and pretrained \texorpdfstring{E$^2$}{E2}-TTT}
\label{sec:implementation}

Row normalization rescales each row of the fast-weight matrix after a gradient update \citep{zhang2025lact,zhong2026rethinking}.
This extra operation changes the map that passes weights to the next block. We first examine which parity codes it permits in a linear memory. We then measure how it changes the sensitivity of a pretrained memory to its incoming weights.

\subsection{Parity with fixed row norms}\label{sec:row-parity}

With positive scalar retention, Section~\ref{sec:multiplicity} rules out exact two-prototype parity codes for the unnormalized update. We now rescale each row to a fixed positive norm, assuming its value before rescaling is nonzero.
At $C=2$, a linear memory can preserve a row's direction after zero or two flips and reverse it after one. Normalization then recovers the exact prototype.
For $C\ge3$, exact two-prototype parity codes remain impossible under positive scalar retention and token-local writes (Appendix~\ref{app:normalization}).

\begin{figure}[!htbp]
\centering
\includegraphics[width=.84\linewidth]{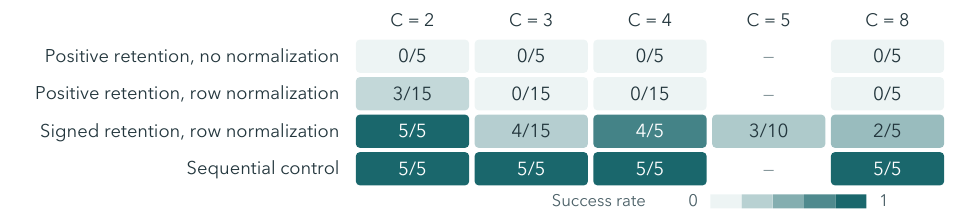}
\caption{Runs reaching $99\%$ training accuracy on parity. Dashes mark untested settings.}
\label{fig:row-gates}
\end{figure}

We train linear memories with block-start parity labels and count runs that reach $99\%$ training accuracy. In successful runs with positive gates, we check the sign of the Rayleigh quotient of the linear part of the update before normalization. We evaluate it along the key with the larger write gate to measure the component of the mapped key along its original direction.
Among models with frozen gradients and positive retention, only those with row normalization at $C=2$ reached the accuracy threshold (Figure~\ref{fig:row-gates}). All three
successful runs retained over $98\%$ accuracy at $L=4096$, 32 times
the training length. In all three runs the Rayleigh quotient had the predicted sign, positive for zero or two flips and negative for one (Appendix~\ref{app:native}).

With signed retention and row normalization, some runs succeeded at
every block size tested. For even $C$, either symbol could have the
negative gate. For odd $C$, all successful runs assigned it to the
flip symbol. When only the neutral symbol has a negative gate, the retention product has sign $(-1)^{C-j}$ for $j$ flips. This agrees with $(-1)^j$ only for even $C$.
For a repeated linear block, exact row normalization permits only fixed points and two-cycles as periodic orbits when every row is nonzero before normalization
(Appendix~\ref{app:normalization}).

\subsection{Jacobian symmetry in pretrained \texorpdfstring{E$^2$}{E2}-TTT}\label{sec:checkpoint}

\paragraph{Jacobian of the weight change.}
We use the 340M checkpoint of E$^2$-TTT with MLP fast weights and sliding-window attention \citep{zhong2026rethinking}.
We perturb the second fast-weight matrix $W$ of the MLP while holding its first matrix fixed.
Let $J$ be the Jacobian of the map from incoming to updated $W$.
We study the Jacobian $J-I$ of the weight change $\Delta W$ to remove the identity contribution from the incoming weights.
With inputs and gates fixed, the frozen gradient update alone has
a symmetric Jacobian. Row normalization can break this symmetry
(Appendix~\ref{app:normalization}). We estimate the relative asymmetry
$\|(J-I)-(J-I)^\top\|_F/\|J-I\|_F$ with Gaussian probes and separately measure the relative weight change $\|\Delta W\|_F/\|W\|_F$.

\paragraph{Ablation at $C=64$.}
We recorded layer inputs and gates on $2048$ WikiText-103 validation
tokens \citep{merity2017pointer}. In five layers, we replayed the
first $64$ tokens as a single block with frozen gradients or as $64$ sequential steps
from the same initial weights. We kept the checkpoint's original inner-loop learning rates for each token. With frozen gradients, $J-I$ remained asymmetric after we disabled momentum and then gradient clipping. Once we also disabled row normalization, $J-I$ was nearly symmetric under both update rules.

\paragraph{Paired comparisons at $C=512$.}
To isolate the effect of row normalization, we compare updates with and without it at the default block size and original inner-loop learning rates. We use eight nonoverlapping windows of $2048$ tokens.
In each window we run the first block with the original model, then
replay the second block in five layers. Within each pair we fix the
incoming weights, momentum buffer, inputs, gates and random probes.
We compare the same 40 window--layer pairs with momentum and gradient clipping
both enabled and both disabled.

Removing row normalization reduced relative asymmetry in every pair under both
settings (Table~\ref{tab:row-pairs}). Even with momentum and gradient clipping
active, mean relative asymmetry fell by more than six orders of magnitude.
The mean relative weight change increased. Row normalization thus
accounts for most of the relative asymmetry in these replays, and the memory
can make a substantial write while responding almost symmetrically
to changes in the incoming weights.

\begin{table}[htbp]
\centering
\caption{Relative asymmetry of $J-I$ and relative weight change in E$^2$-TTT across 40 window--layer pairs.}
\label{tab:row-pairs}
\small
\setlength{\tabcolsep}{3.2pt}
\begin{tabular}{@{}llccc@{}}
\toprule
Momentum and & Row & \multicolumn{2}{c}{Relative asymmetry} & Mean relative \\
\cmidrule(lr){3-4}
gradient clipping & normalization & Mean & Maximum & weight change \\
\midrule
On & On  & $5.41\times10^{-2}$ & $9.91\times10^{-2}$ & $.0353$ \\
On & Off & $2.35\times10^{-8}$ & $8.38\times10^{-8}$ & $.0912$ \\
Off & On  & $7.65\times10^{-4}$ & $1.88\times10^{-3}$ & $.000311$ \\
Off & Off & $1.74\times10^{-10}$ & $8.21\times10^{-10}$ & $.0805$ \\
\bottomrule
\end{tabular}
\end{table}

\paragraph{Second differences at $C=8$.}
In E$^2$-TTT, later retention and momentum gates influence the
coefficient of each write \citep{zhong2026rethinking}. The token-local assumption of Theorem~\ref{thm:count} therefore need not hold. We use~\eqref{eq:theta} as a reference and measure its residual. From the same incoming weights, we form
eight-token blocks from two recorded inputs with zero, one or two
copies of the first. Across the five layers, every head had $|\theta|<8\times10^{-7}$. With all operations active, the relative residual was below $8\times10^{-6}$. Together, these measurements place the one-copy successor within $4.4\times10^{-6}\|W\|$ of the midpoint of the other two (Appendix~\ref{app:native}).

\paragraph{Token order at higher inner-loop learning rates.}
In a separate stress test, we scale the inner-loop learning rates by a factor
of $10^4$ to amplify the small difference between the two update rules
at $C=64$. We again compare one frozen block with 64 sequential
steps, with momentum, clipping and row normalization disabled.
Relative asymmetry exceeds $.6$ for sequential steps but stays below
$2\times10^{-7}$ for frozen gradients. We also permute the tokens and
their gates together. The permutation has a large effect on the sequential update and little effect on the update with frozen gradients. The learned retentions are near
one, so reordering the tokens changes their suffix weights little.
Thus the two probes measure different properties. Relative asymmetry
compares responses to changes in the incoming weights, while the
permutation test changes the order of the inputs (Appendix~\ref{app:native}).

\section{Conclusion}
We show that freezing gradients limits how closely a fast-weight memory can follow a cycle.
In a linear memory, an exact return after three repetitions of a block forces the two intermediate states to coincide.
For modular counting with unit retention and token-local writes, we distinguish tracking one prototype per residue from predicting the residue exactly.
With two tokens per block and $m\ge3$, the smallest relative prototype radius is $\tfrac12\sin(\pi/m)$.
At any fixed relative tolerance in $(0,1/2)$, the largest feasible block size grows as $\sqrt m$.
For exact prediction with $C,m\ge2$, convex losses and positive step sizes require at least $C+m$ reachable states.
We attain this minimum with a single scalar weight.
Allowing nonconvex losses saves one state only for parity with odd $C$.
At modulus 13, our construction and all five models trained with random Fourier features counted correctly on every test sequence.
Despite this agreement, only our construction kept the error on every one-step transition from a prototype below $D_{\min}/8$.

\label{mainend}\par
\nonfrenchspacing
\begingroup
\raggedright
\bibliographystyle{linkedplainnat}
\bibliography{refs}
\endgroup

\appendix
\AddToHook{env/table/begin}{\setlength{\abovecaptionskip}{5pt}\setlength{\belowcaptionskip}{5pt}}

\section{Proofs and constructions}\label{app:proofs}
\subsection{Linear block updates (Theorem~\ref{thm:block})}\label{app:linear}

For the loss $\tfrac12\|Wk_t-v_t\|^2$, the gradient is
$(Wk_t-v_t)k_t^\top$. Substituting into~\eqref{eq:frozen}, we obtain the
linear part in~\eqref{eq:linear-frozen} and the offset $V_b=\sum_t c_t v_t k_t^\top$.
Right multiplication by the symmetric matrix $\sum_t c_t k_t k_t^\top$ and elementwise
multiplication by $\Gamma_b$ are both self-adjoint under
the Frobenius inner product. Thus $T_b$ is self-adjoint for every choice
of the real coefficients $c_t$.

\begin{proof}[Proof of Theorem~\ref{thm:block}]
Let $T=T_b$ and $d=W_1-W_0$. Repeating the same block applies the same
affine map at every boundary, so $W_{j+1}-W_j=T^jd$. We subtract the
right side of~\eqref{eq:closure} from the left and use self-adjointness to obtain
\[
 \|d+Td+T^2d\|^2-\|Td\|^2-\|d+Td\|^2-\|Td+T^2d\|^2
 =2\big(\langle d,T^2d\rangle-\|Td\|^2\big)=0 .
\]
For $m=3$, the first and last states have the same label, so
$\|W_3-W_0\|\le2\varepsilon$. Each distance on the right of
\eqref{eq:closure} is at least $D_{\min}-2\varepsilon$.
If $2\varepsilon<D_{\min}$, this gives
$2\varepsilon\ge\sqrt3(D_{\min}-2\varepsilon)$, as claimed.
Larger radii already satisfy the bound.

For $m\ge4$, we compare the displacements after two blocks and after $m$ blocks.
Let $p_m(t)=1+t+\cdots+t^{m-1}$.
We claim that $|p_m(t)|\ge|1+t|$ for every real $t$.
For even $m$ use $p_m(t)=(1+t)(1+t^2+\cdots+t^{m-2})$.
For odd $m$ and $t\ge-1$, we have $p_m(t)=1+t+t^2p_{m-2}(t)$
and $p_{m-2}(t)\ge0$ since $m-2$ is odd. For $t=-u<-1$ and odd $m$,
$(1+u^m)/(1+u)\ge u-1$. This proves the claim.
The real spectral theorem \citep[Sec.~7B]{axler2024linear} now gives
\[
 D_{\min}-2\varepsilon\le \|W_2-W_0\|
 =\|(I+T)d\|\le\|p_m(T)d\|=\|W_m-W_0\|\le2\varepsilon .
\]
The outer inequalities follow because $b^2$ and $b^m$ have labels
$\pi(b)^2\ne e$ and $\pi(b)^m=e$, respectively. Thus $\varepsilon\ge D_{\min}/4$.
\end{proof}

\begin{proof}[Proof of Proposition~\ref{prop:span}]
Let $s,k$ be nonnegative integers. Set $A=T_b^2$ and $h=W_{s+2}-W_s$. The successive two-block
displacements starting at $s,s+2,\ldots,s+4k$ are $A^jh$ for
$j=0,\ldots,2k$. Their sum is $W_{s+4k+2}-W_s$. In an orthonormal
eigenbasis of the positive semidefinite operator $A$, each eigenvalue
$q\ge0$ satisfies
\[
 \sum_{j=0}^{2k}q^j=q^k+\sum_{j=0}^{k-1}(q^j+q^{2k-j})
 \ge(2k+1)q^k .
\]
Equality holds for $k=0$. For $k>0$, we apply the arithmetic--geometric
mean inequality to each pair, taking $q^0=1$ even at zero.
Squaring the coordinate bounds and summing proves~\eqref{eq:span}.
If the outputs at $W_{s+2k}$ and $W_{s+2k+2}$ differ by at least $D_o$,
the Lipschitz condition gives $\|A^kh\|\ge D_o/\Lambda$.
The diameter of $\{W_s,\ldots,W_{s+4k+2}\}$ is at least the distance between its endpoints.
\end{proof}

\paragraph{The two-swap example and other block sizes.}
Let $P_s,P_t$ be the orthogonal projections onto the lines spanned by $(e_1-e_2)/\sqrt2$ and $(e_1-e_3)/\sqrt2$,
respectively. With zero targets, unit retention and step size two, the
sequential update on a row is right multiplication by
\[
 (I-2P_s)(I-2P_t)=I-2(P_s+P_t)+4P_sP_t .
\]
Reversing the swaps changes the cross term to $4P_tP_s$. Starting
at $e_1$ and repeating the original block gives $e_2,e_3,e_1$ at successive boundaries.
The frozen sum and frozen mean multiply the row by $I-2(P_s+P_t)$ and $I-(P_s+P_t)$, respectively.
Let $\bar e=(e_1+e_2+e_3)/3$. Both matrices fix $\bar e$, and
$(e_1-\bar e)(P_s+P_t)=\tfrac32(e_1-\bar e)$. The displacement from
$\bar e$ is therefore multiplied by $-2$ or $-1/2$ at each block.

For even $C$, append pairs of identical transpositions to $(12)(13)$ until
the block has length $C$. Its product still has order three. For odd
$C\ge3$, begin with the four-cycle $(12)(13)(14)$ and append such pairs.
Repeating the resulting block three or four times gives the claimed
length bound using only transpositions.

\paragraph{Groups generated by an alphabet with a neutral symbol.}
For $C\ge2$, we can pad any generator $s$ or pair of generators $st$
with neutral symbols to form a single block. Theorem~\ref{thm:block} forces
$s^2=t^2=(st)^2=e$ for a code with $\varepsilon<D_{\min}/8$ at all lengths. It follows that
$st=(st)^{-1}=t^{-1}s^{-1}=ts$. All generators commute and have order
at most two. Hence the group is an elementary abelian $2$-group. Without
a neutral symbol, the products available at length $C$ can differ from
the individual generators.

\paragraph{Continuous readouts on bounded trajectories.}
Suppose the trajectory is bounded. Then $T^r d=W_{r+1}-W_r$ is also bounded,
so $d$ is orthogonal to every eigenspace of $T$ whose eigenvalue $\lambda$ satisfies $|\lambda|>1$.
A nonzero component at $+1$ would cause linear drift in $W_r$.
Thus $W_{r+2}-W_r=T^r(I+T)d$ tends to zero, since $I+T$
annihilates the $-1$ eigenspace and powers of $T$ decay on all remaining
components of $d$. A continuous readout on the compact closure of the trajectory is uniformly
continuous. Its outputs at $W_r$ and $W_{r+2}$ therefore approach each
other. If $\pi(b)$ has order $m>2$, then for every multiple $r$ of $m$,
$b^r$ represents the identity and $b^{r+2}$ does not. A readout that detects returns to the identity cannot maintain a
fixed positive output separation at all lengths.

\subsection{Counting identities and prototype bounds (Theorem~\ref{thm:count})}\label{app:count}

\paragraph{Second differences and the parity bound.}
For fixed $W$, let $g_x(W)=-c(x)\nabla\ell_x(W)/C$ be
the contribution of one token $x$ to the frozen update. Then
\[
 F_j(W)=\gamma_a^j\gamma_e^{C-j}W+j\bigl(g_a(W)-g_e(W)\bigr)+Cg_e(W).
\]
The centered second difference in $j$ cancels the last two terms.
Factoring the remaining retention terms gives~\eqref{eq:theta}. In particular,
$F_0(W)+F_2(W)-2F_1(W)=\theta W$. We take empty products to equal one,
so the identity also holds when a retention gate is zero.

Consider a reachable state $W$ with parity $q$. Blocks with zero or two flips
end within $\varepsilon$ of $u_q$, while a block with one flip ends
within $\varepsilon$ of $u_{1-q}$. In the identity above, replacing the three
successors by their prototypes introduces an error of at most $4\varepsilon$.
Replacing $W$ by $u_q$ adds at most $|\theta|\varepsilon$. Hence
\[
 \|\theta u_q-2(u_q-u_{1-q})\|\le(4+|\theta|)\varepsilon .
\]
Subtracting the two parity relations and using $\theta\le4$ gives
$(4-\theta)\|u_0-u_1\|\le 2(4+|\theta|)\varepsilon$, which proves
\eqref{eq:parity}. For retentions in $[0,1]$, we have $0\le\theta\le1$,
so $\varepsilon/D_{\min}\ge(4-\theta)/(2(4+\theta))\ge3/10$.
We evaluate each continuation at a reachable state, so we need no Lipschitz
bound on the gradients. For a generator of order $m$, we can reach any
residue in at most $m-1$ blocks with one increment each. Each continuation
adds one block, giving the stated length bound for parity and for orders three and four.

\paragraph{Prototype radius for orders three and four.}
For a generator $a$ of order $m=3$ or $4$, write $w_r=u_{a^r}$ and take indices modulo $m$.
From a reachable state with label $a^r$, the blocks with zero, one and two increments
give successors within $\varepsilon$ of $w_r,w_{r+1},w_{r+2}$, respectively.
In the second-difference identity, replacing the successors by their prototypes
changes the left side by at most $4\varepsilon$. Replacing the incoming state by $w_r$
changes the right side by at most $|\theta|\varepsilon$. For the cyclic shift
$(Sw)_r=w_{r+1}$, we obtain
\[
  \big\|[((S-I)^2-\theta I)w]_r\big\|
    \le (4+|\theta|)\varepsilon .
\]
The same estimate holds for the mixed difference in
Appendix~\ref{app:slots} with $\beta$ in place of $\theta$ when all other tokens
are neutral. Both one-increment blocks then have target $w_{r+1}$.
We use the root-mean-square norm over $r$ to compare this residual with
the two-step differences $(S^2-I)w$. The discrete Fourier basis diagonalizes the cyclic shift
\citep[Sec.~3.1]{gray2006toeplitz}. On Fourier mode $k$, the shift has eigenvalue $z=\exp(2\pi i k/m)$. The residual and the two-step differences have multipliers $(z-1)^2-\theta$ and $z^2-1$, respectively. The latter vanishes at $z=\pm1$. On every other mode, the ratio of their magnitudes is
\[
  b_3(\theta)=\frac{\sqrt{\theta^2-3\theta+9}}{\sqrt{3}}
  \quad(m=3),\qquad
  b_4(\theta)=\frac{\sqrt{\theta^2+4}}{2}
  \quad(m=4).
\]
Since $r+2\not\equiv r\pmod m$ for both orders, each entry of $(S^2-I)w$ has norm
at least $D_{\min}$. By Parseval's identity \citep[Ch.~7]{stein2003fourier},
the root-mean-square residual is at least $b_m(\theta)D_{\min}$.
The pointwise estimate bounds it above by $(4+|\theta|)\varepsilon$.
Thus $\varepsilon/D_{\min}\ge b_m(\theta)/(4+|\theta|)$. Set $t=|\theta|$.
Replacing a negative $\theta$ by $t$ decreases $b_3$ and leaves $b_4$ unchanged.
The derivatives of $b_3(t)^2/(4+t)^2$ and $b_4(t)^2/(4+t)^2$ are $(11t-30)/(3(4+t)^3)$ and $2(t-1)/(4+t)^3$, respectively.
The minima of the unsquared ratios are therefore $3/(2\sqrt{37})$ at $\theta=30/11$ and $1/(2\sqrt5)$ at $|\theta|=1$. Both exceed $1/8$.

\paragraph{Exact prototype tracking for a generator of arbitrary order.}
Let $w_r=u_{a^r}$ denote the prototype for $a^r$. In an exact code, we
start at $w_r$ and apply blocks with zero, one or two increments.
The successors $w_r,w_{r+1},w_{r+2}$ satisfy the recurrence
\begin{equation}
  w_{r+2}-2w_{r+1}+(1-\theta)w_r=0 .
  \label{eq:prototype-recurrence}
\end{equation}
The sequence has period $m$, and the characteristic roots are $1\pm\sqrt\theta$.
If $\theta=0$, the first differences are constant, so periodicity forces $w_r$ to be constant.
Otherwise the roots are distinct. A nonconstant periodic
solution requires a root of unity other than one. For $\theta<0$ both
roots have modulus greater than one. For $\theta\ge0$ both roots are real,
so the only candidate is $-1$, attained only at $\theta=4$. At that value
the other root is $3$, so periodicity forces $w_{r+1}=-w_r$.
Thus no generator of order greater than two admits an exact code with distinct
prototypes. For parity, we set $\gamma_e=1$, $\gamma_a=-1$ and all writes to zero.
Each block multiplies the incoming weights by $(-1)^j$, giving an exact
two-state parity code for any nonzero initial state.

\paragraph{Unit retention.}
If $\gamma_a=\gamma_e=1$, the maps from a fixed $W$ have the form
$F_j(W)=F_0(W)+jv$ for $v=g_a(W)-g_e(W)$. For any reachable $W$ and $2\le m\le C$,
$F_0(W)$ and $F_m(W)$ represent the same residue, so
$m\|v\|\le2\varepsilon$. The successors $F_0(W)$ and $F_1(W)$ represent distinct
residues, which requires $\|v\|\ge D_{\min}-2\varepsilon$. Combining the
inequalities gives $\varepsilon\ge D_{\min}/(2+2/m)$.

\paragraph{Exact codes with scalar and channel-wise retention gates.}
For $C\ge2$, we can reach any element $g$ of the generated group by padding each generator with neutral symbols.
For a nonidentity generator $a$, we apply~\eqref{eq:prototype-recurrence} along $g,ga,ga^2,\ldots$.
With a scalar gate shared across coordinates, exactness and separation force $u_{ga}=-u_g$.
Starting at the identity, every such generator therefore leads to the same prototype.
Distinct group elements have distinct prototypes, so there can be at most one nonidentity generator, of order two.
To attain $\theta=4$, we need $\{\gamma_a,\gamma_e\}=\{-1,1\}$ and $\gamma_e^{C-2}=1$.
The block retention is $+1$ for zero increments and $-1$ for one increment.
These factors already give the required successors, so the writes sum to zero at each prototype for both blocks.

With channel-wise signed gates, we can track $k$ parity bits independently.
We initialize each coordinate to one, set all writes to zero and reverse the signs of the coordinates specified by each symbol.
This gives an exact code for $\mathbb Z_2^k$ at every block boundary.

\paragraph{Perturbations of the second-difference identity.}
Suppose that $F_0(W)+F_2(W)-2F_1(W)=\theta W+R(W)$ with $\|R(W)\|\le r$ at both incoming states in the parity proof. Applying the triangle inequality once for each parity gives
\[
 (4-\theta)D_{\min}\le 2(4+|\theta|)\varepsilon+2r .
\]
The ratio $r/D_{\min}$ therefore measures how much a departure from the identity can relax the parity bound.

\subsubsection{One-step error from exact prototypes}\label{app:prototype-error}
Let $u,v$ be the two parity prototypes, with $D_{\min}=\|u-v\|$.
We apply $F_0,F_1,F_2$ to each prototype and measure the maximum
distance $\delta$ to the target prototype over these six transitions.
Starting at $u$, the three targets are $u,v,u$. Substituting them into~\eqref{eq:theta} gives
$\|(2-\theta)u-2v\|\le4\delta$, since the absolute coefficients
of the three errors sum to four. Starting at $v$ gives
$\|(2-\theta)v-2u\|\le4\delta$. Subtracting the two residuals
and applying the triangle inequality gives $(4-\theta)D_{\min}\le8\delta$. In particular,
if $0\le\gamma_e,\gamma_a\le1$ then $\theta\le1$ and
$\delta/D_{\min}\ge3/8$. Unit retention gives $\theta=0$ and the stronger bound $\delta/D_{\min}\ge1/2$.
These bounds apply to the relative one-step error in Figure~\ref{fig:direct},
where we reset the weights to a prototype before each transition.
The radius in~\eqref{eq:parity} also allows error in the incoming state.

\subsection{Order-dependent coefficients and position-dependent writes}\label{app:extensions}
\subsubsection{Proof of Proposition~\ref{prop:schedule}}\label{app:schedule}
\begin{proof}
Let $D=u_1-u_0$. For each starting parity, choose a reachable state within $\varepsilon$ of its prototype.
Replacing this state by its prototype changes the output of each affine map by at most $L_{\rm op}\varepsilon$.
The original successor lies within $\varepsilon$ of the target prototype.
Subtracting the two relations cancels the affine offset and gives $\|T_{b_j}D-(-1)^jD\|\le2(1+L_{\rm op})\varepsilon$.
Write $p=\|Dk_a\|^2/\|D\|^2$ and $q=\|Dk_e\|^2/\|D\|^2$. Both are nonnegative.
The Rayleigh quotient $\langle D,T_{b_j}D\rangle/\|D\|^2$ equals $h_j-A_jp-E_jq$ with $h_j=\langle D,\Gamma_{b_j}\odot D\rangle/\|D\|^2\in[0,1]$.
By Cauchy--Schwarz, the quotient lies within $\tau=2(1+L_{\rm op})\varepsilon/\|D\|$ of $(-1)^j$.
For $j=0,2$, we obtain $E_0q\le\tau$ and $A_2p\le\tau$. For $j=1$, the coefficient inequalities give
$1-\tau\le A_1p+E_1q\le A_2p+E_0q\le2\tau$, which proves the claim.
\end{proof}

\paragraph{Suffix weighting.}
For $b_j=a^je^{C-j}$, suppose token $x$ receives weight $\eta_x$ times
the product of all later retentions, as in Section~\ref{sec:setup}.
The total flip coefficients are $A_1=\eta_a\gamma_e^{C-1}$ and
$A_2=\eta_a(1+\gamma_a)\gamma_e^{C-2}$. With $0<\gamma_a,\gamma_e\le1$
and $\eta_a,\eta_e\ge0$, these obey $A_1\le A_2$. Likewise,
$E_0-E_1=\eta_e\gamma_e^{C-1}\ge0$. The unnormalized suffix weights therefore
satisfy the hypotheses of Proposition~\ref{prop:schedule}. For normalized weights,
we must include the normalization factors when checking these inequalities.

\subsubsection{Position-dependent writes and a four-block test}\label{app:slots}
Choose two distinct positions $p,q$ in a block and fix the remaining tokens.
At each chosen position put $e$ (bit zero) or $a$ (bit one). Write $F_{ij}(W)$ for the successor of $W$ when the bits at $p,q$ are $i,j$, respectively.
Suppose each additive write depends only on its own token, its position and $W$.
Each write cancels in the mixed difference, since it depends on at most one of the two bits. For scalar gates in $[-1,1]$ that also depend only on the position and symbol,
\[
 F_{11}(W)-F_{10}(W)-F_{01}(W)+F_{00}(W)=\beta W,\qquad
 \beta=\Gamma_{\mathrm{other}}(\gamma_{a,p}-\gamma_{e,p})(\gamma_{a,q}-\gamma_{e,q}),
\]
where $\Gamma_{\mathrm{other}}$ is the product of the remaining gates.

Set the remaining tokens to $e$. The four blocks $00,10,01,11$ then advance the residue by $0,1,1,2$.
The bounds for orders two, three and four in Appendix~\ref{app:count} follow with $\beta$ in place of $\theta$.
More generally, suppose the fixed tokens contain $h$ flips. From parity $r$, the targets of $00$ and $11$ are now $u_{r+h}$ and those of $10$ and $01$ are $u_{1-r+h}$, with indices modulo two.
Their mixed difference is $2(-1)^h(u_r-u_{1-r})$. Replacing the four successors and the starting state by prototypes costs at most $(4+|\beta|)\varepsilon$ for each starting parity.
Subtracting the relations for the two parities gives
\[
 |4(-1)^h-\beta|D_{\min}\le 2(4+|\beta|)\varepsilon .
\]
With unit retention the mixed difference vanishes even for position-dependent keys. A short convolution, as in Gated DeltaNet \citep{yang2025gated}, can change neighboring keys when one token changes. Such writes need not cancel.

\paragraph{Affine classification of four blocks.}
Fix the incoming weights and all other tokens, and abbreviate the four successors by $F_{ij}$. The mixed difference is
the coefficient of the interaction term in their multilinear expansion
on two bits \citep[Ch.~1]{odonnell2014analysis}. Under unit retention and
position-dependent writes of the form above, the identity gives
$F_{00}+F_{11}=F_{10}+F_{01}$. Thus the two segments joining states
with the same parity share a midpoint, even if some vertices coincide.
For any affine score $h$, the same equality holds for the sums of the
endpoint scores. Assign positive scores to even parity and suppose $F_{00}$ has even parity. Then
\[
 \min\{h(F_{00}),h(F_{11}),-h(F_{10}),-h(F_{01})\}\le0.
\]
If ties favor even parity, both odd scores must be negative and both even scores nonnegative.
If ties favor odd parity, both even scores must be positive and both odd scores nonpositive.
Either rule contradicts equality of the sums.
Changing the starting parity or the parity of the fixed tokens only exchanges the labels.
An affine threshold must therefore misclassify at least one of the four blocks.

\subsection{Optimal prototype error and block size}\label{app:geometry}

We take residue indices modulo $m$. With unit retention and token-local
additive writes, the successors from fixed incoming weights $W$ form an
arithmetic progression in the increment count $j$. Writing $g_x(W)$ for the
contribution of one token as in Appendix~\ref{app:count}, we obtain
$F_j(W)=W+Cg_e(W)+j(g_a(W)-g_e(W))$.

\paragraph{Realizing prescribed successors with gradient writes.}
Suppose the prototypes $u_r\in\RR^d$ have minimum separation $D_{\min}$.
For each residue $r$, choose endpoints $z_{r,e}$ and $z_{r,a}$ so that
for all $0\le j\le C$,
\[
 z_{r,j}:=(1-j/C)z_{r,e}+(j/C)z_{r,a}
 \quad\text{satisfies}\quad
 \|z_{r,j}-u_{r+j}\|\le R,\qquad R<D_{\min}/2 .
\]
We construct losses that map every $W$ in the closed ball of radius $R$
around $u_r$ to $z_{r,j}$ for a block with $j$ increments. Choose radii
$R<R_0<R_1<D_{\min}/2$. For a smooth cutoff \citep[Lemmas~2.20--2.22]{lee2013smooth}, take $b(s)=e^{-1/s}$ for
$s>0$ and $b(s)=0$ otherwise. Then
$H(s)=b(1-s)/(b(s)+b(1-s))$ equals one for $s\le0$ and zero for
$s\ge1$. Define
\[
 \chi_r(W)=H\!\left(\frac{\|W-u_r\|^2-R_0^2}{R_1^2-R_0^2}\right),
 \qquad
 \ell_x(W)=\tfrac12\|W\|^2-\sum_{r=0}^{m-1}\chi_r(W)
                         \langle z_{r,x},W\rangle,\quad x\in\{e,a\}.
\]
The cutoffs have disjoint supports, and $\chi_r$ is constant at one throughout
a neighborhood of the ball around $u_r$. Hence $\nabla\ell_x(W)=W-z_{r,x}$
on that ball. A unit step along the negative mean frozen gradient sends $W$ to $z_{r,j}$
within distance $R$ of $u_{r+j}$. Starting from $u_0$, induction over blocks
gives a code of radius $R$. Each loss is a quadratic plus a compactly supported
smooth perturbation. It is bounded below and has a bounded Hessian, so its
gradient is globally Lipschitz. For $C=1$, choose
any separated prototypes and take $z_{r,e}=u_r$, $z_{r,a}=u_{r+1}$
and $R=0$. This gives $\rho_*(1,m)=0$.

\begin{proof}[Proof of Theorem~\ref{thm:optimal}]
We first prove a lower bound for every $C\ge2$. We can reach each residue
$r$ using blocks with one increment. From the same incoming state at $r$,
the successors for $j=0,1,2$ have zero second difference. Replacing them by
their target prototypes gives
\[
  \|u_{r+2}-2u_{r+1}+u_r\|\le4\varepsilon.
\]
Let $(Su)_r=u_{r+1}$ and equip the sequence of prototypes with the
root-mean-square norm over $r$. The discrete Fourier transform
diagonalizes $S$ at the $m$th roots of unity
\citep[Sec.~3.1]{gray2006toeplitz}. The constant mode contributes zero to
$(S-I)u$, and each nonconstant mode has an eigenvalue $z$ satisfying
$|z-1|\ge2\sin(\pi/m)$. Applying Parseval's identity coordinatewise
\citep[Ch.~7]{stein2003fourier} gives
\[
 4\varepsilon\ \ge\ \|(S-I)^2u\|_{\mathrm{rms}}
 \ \ge\ 2\sin(\pi/m)\|(S-I)u\|_{\mathrm{rms}}
 \ \ge\ 2\sin(\pi/m)D_{\min}.
\]
The middle inequality is the discrete Wirtinger inequality for the
zero-mean sequence $(S-I)u$ \citep[Thm.~10]{fan1955discrete}.

To attain this bound at $C=2$, place $u_r=(\cos(2\pi r/m),\sin(2\pi r/m))$
on the unit circle. Then $D_{\min}=2\sin(\pi/m)$. Let
$\Delta_r=u_r-2u_{r+1}+u_{r+2}$. Choose the three successors
\[
  u_r-\Delta_r/4,\qquad u_{r+1}+\Delta_r/4,\qquad
  u_{r+2}-\Delta_r/4 .
\]
The corrections contribute $-\Delta_r$ to the second difference, so
the three successors form an arithmetic progression. As $\Delta_r=-4\sin^2(\pi/m)u_{r+1}$,
each successor lies at distance $R=\|\Delta_r\|/4=\sin^2(\pi/m)$ from its target.
For $m\ge3$, the relative radius is $R/D_{\min}=\tfrac12\sin(\pi/m)<1/2$.
We can therefore use the first and last successors as $z_{r,e}$ and
$z_{r,a}$ in the loss construction above. The resulting code attains the lower bound
on the relative radius over all histories.
\end{proof}

\begin{proof}[Proof of Theorem~\ref{thm:scale}]
For each residue $r$, choose one reachable state and write its successors
as $a_r+jv_r$, $0\le j\le C$. The radius constraint gives
$\|a_r+jv_r-u_{r+j}\|\le\varepsilon$. Adjacent targets are separated by
at least $D_{\min}$, hence $\|v_r\|\ge D_{\min}-2\varepsilon$.
Comparing the endpoints gives
$\|Cv_r-(u_{r+C}-u_r)\|\le2\varepsilon$. The prototype differences sum
to zero over $r$, so the mean slope $\bar v=m^{-1}\sum_r v_r$ obeys
$\|\bar v\|\le2\varepsilon/C$.

For $1\le s\le q$, compare the progression from $r$ with that from
$r+s$. At target $u_{r+s}$ the points $a_r+sv_r$ and $a_{r+s}$ are at
most $2\varepsilon$ apart. At target $u_{r+C}$ the points $a_r+Cv_r$
and $a_{r+s}+(C-s)v_{r+s}$ satisfy the same bound. Subtracting gives
\[
 \|v_r-v_{r+s}\|\le\frac{4\varepsilon}{C-s}
                 \le\frac{8\varepsilon}{C}.
\]
The forward distance between any two residues is at most $m-1$.
We can cover this distance in at most $N$ steps of size at most $q$.
By the triangle inequality, each $v_r$ is within $8N\varepsilon/C$ of
every other slope and hence of their mean. Combining this estimate with
the bounds on $\|v_r\|$ and $\|\bar v\|$ gives
$D_{\min}-2\varepsilon\le (2+8N)\varepsilon/C$.
We rearrange this inequality and use the Fourier bound for $C\ge2$ to obtain
$\varepsilon/D_{\min}\ge L_{C,m}$.

For the sufficient condition, use the same regular polygon and set
$z_{r,e}=u_r$ and $z_{r,a}=u_{r+C}$. Put $\omega=2\pi/m$ and write
$f(t)=(\cos(\omega(r+t)),\sin(\omega(r+t)))$. The $j$th successor
interpolates $f(0)$ and $f(C)$ with weights $1-j/C$ and $j/C$. Taylor
expansion of these two endpoints around $j$ cancels the linear terms in
their weighted sum. Since $\|f''(t)\|=\omega^2$, the interpolation error
is at most $\omega^2j(C-j)/2\le\omega^2C^2/8$. Dividing by
$D_{\min}=2\sin(\pi/m)$ gives $U_{C,m}$. If $U_{C,m}\le\tau<1/2$, the
successors lie in disjoint target balls of radius $\tau D_{\min}$. Our loss construction therefore gives a code of relative radius at most $\tau$,
including the case $U_{C,m}=\tau$.

To obtain the asymptotic upper bound, note that $q\ge C/3$ for all
$C\ge2$. Thus $N\le1+3(m-1)/C$ and any feasible $C\ge2$ satisfies
\[
  (1-2\tau)C^2\le 10\tau C+24\tau(m-1).
\]
This proves finiteness and $C_\tau(m)=O_\tau(\sqrt m)$. Conversely, the
sufficient condition holds for all integers
$2\le C\le(2m/\pi)\sqrt{\tau\sin(\pi/m)}$. For fixed $\tau>0$ the
right side is asymptotic to $2\sqrt{\tau m/\pi}$. Taking the floor gives the matching lower bound on the growth rate of $C_\tau(m)$.
\end{proof}

\paragraph{Integer bounds in Figure~\ref{fig:geometry}.}
If $\tfrac12\sin(\pi/m)>\tau$, the Fourier bound excludes every $C\ge2$,
so both endpoints equal one. Otherwise, Theorem~\ref{thm:optimal} guarantees
that $C=2$ is feasible. We take the larger of two and
$\lfloor(2m/\pi)\sqrt{\tau\sin(\pi/m)}\rfloor$ as the lower endpoint.
In either case, the upper endpoint is the largest element of
$\{1\}\cup\{C\in\mathbb Z:C\ge2,\ L_{C,m}\le\tau\}$.

\begin{proof}[Proof of Proposition~\ref{prop:polygon}]
We first relate the one-step error to the derivative of the increment loss
along the unit circle. Set $p(t)=-\ell_a(u(t))$. On a block with two increments,
$F_2(x)=x-\nabla\ell_a(x)$. At $t_r=r\alpha$, the unit tangent $u'(t_r)$
is orthogonal to $u_r$, so the chain rule gives
\[
 p'(t_r)=\langle u'(t_r),F_2(u_r)\rangle
 \ge \langle u'(t_r),u_{r+2}\rangle-E_mD_{\min}
 =\sin(2\alpha)-E_mD_{\min}.
\]
If $E_m<B_m$, all these derivatives are positive. Averaging over rotations gives
$q(t)=m^{-1}\sum_{r=0}^{m-1}p(t+r\alpha)$ with $q'(0)>0$,
so $q$ is nonconstant. This average multiplies the Fourier
coefficient at frequency $k$ by $m^{-1}\sum_r e^{ik r\alpha}$, which
equals one when $m$ divides $k$ and zero otherwise. By uniqueness of Fourier
coefficients \citep[Ch.~2]{stein2003fourier}, $p$ and hence the increment
loss on the circle must have a nonzero Fourier coefficient at a nonzero
multiple of $m$. A quadratic loss restricted to the circle has frequencies
only in $\{0,\pm1,\pm2\}$, so $E_m\ge B_m$ for this class. The bound uses
only $F_2$ and holds for any affine $F_2$ with a symmetric linear part.
Indeed, $I-F_2$ is then the gradient of a quadratic function that may include a linear term.

To attain the bound, choose $\ell_e(x)=0$ and
$\ell_a(x)=\sin^2(\alpha)\|x\|^2$. Then $F_j(x)=(1-j\sin^2\alpha)x$.
The distances to the target vertices for $j=0,2$ are zero and $\sin(2\alpha)$, respectively.
For $j=1$, writing $c=\cos\alpha$, the squared error is
$\sin^2\alpha+c^2(1-c)^2\le 2\sin^2\alpha\le\sin^2(2\alpha)$,
since $0<\alpha\le\pi/4$. These convex losses attain $B_m$.

For comparison, if we allow arbitrary linear maps $F_j(x)=(U+jV)x$
without the gradient constraint, write $R$ for rotation by $\alpha$.
The choices $U=I+(1-c)R/2$ and $V=cR-I$ reproduce the three corrected
successors in the proof of Theorem~\ref{thm:optimal} at each vertex.
This follows by substituting $R^2-2cR+I=0$ and $\Delta_r=-2(1-c)Ru_r$
into the formulas for $j=0,1,2$. These maps attain $E_m=\tfrac12\sin(\pi/m)$.
The same second-difference bound proves optimality for one step from each vertex.
\end{proof}

\subsection{Proof of Theorem~\ref{thm:cost} and scalar constructions}
\label{app:readout}

With unit retention and token-local writes $g_x(W)$ as in Appendix~\ref{app:count},
we have $F_j(W)=W+(C-j)g_e(W)+jg_a(W)$, which gives~\eqref{eq:readout-line}. For exact prediction, a fixed readout $h$ must map each reachable $W$ to a residue in $\{0,\ldots,m-1\}$ and satisfy $h(F_j(W))\equiv h(W)+j\pmod m$.
Since $F_0(W)$ and $F_1(W)$ have different labels, $V(W)\ne0$
at every reachable state.

\paragraph{Lower bound on the number of reachable states.}
Starting at residue zero, we can reach any residue in at most $m-1$ blocks
with one increment each. For each residue $r$, choose one reachable state
and denote its $C+1$ successors by $P_{r,j}$, $0\le j\le C$. To count
distinct points in $S=\{P_{r,j}:r\in\mathbb Z_m,\ 0\le j\le C\}$,
we order them by a linear functional that is injective on $S$. Such a
functional exists because each pair of distinct points excludes only one
hyperplane in the dual space, and there are finitely many pairs.
As $j$ increases, each progression is strictly increasing or strictly
decreasing in this order. Its labels are $r,r+1,\ldots,r+C$ modulo $m$.

If $C=2k$, each middle point $P_{r,k}$ has at least $k$ points of $S$ on
each side. Removing the first and last $k$ points of $S$ therefore leaves
a point of every residue, so $|S|\ge2k+m=C+m$.

Now let $C=2k+1$, with $k\ge1$ since $C\ge2$. Removing the first and
last $k$ points leaves both central points of each progression. Their
labels $(r+k,r+k+1)$ cover all $m$ residues, so $|S|\ge C+m-1$.
For $m=2$, this already gives $C+1$.

For $m>2$, suppose equality holds. Each residue then has exactly one
remaining point. Let $P$ be the leftmost remaining point and $s$ its
label. The central pairs with labels $(s-1,s)$ and $(s,s+1)$ in order
of increasing $j$ must both contain $P$. Their other points lie to its
right in the sorted order. Thus $P$ is the left central point of both
progressions. Each contains exactly $k$ points to the left of $P$,
accounting for all such points in $S$. In particular, $P$ has the same
immediate left neighbor in both progressions. In the first progression,
the labels decrease to the right from $s$ to $s-1$, so this neighbor
has label $s+1$. In the second, the labels increase to the right, so
the same neighbor has label $s-1$. These labels differ modulo $m>2$,
a contradiction. Hence $|S|\ge C+m$ for odd $C$ and $m>2$.

\paragraph{The extra state for parity under convex losses.}
Consider $m=2$ and odd $C\ge3$. Suppose there are exactly $C+1$ reachable
weights. The $C+1$ distinct successors of any one weight exhaust the
reachable set. Thus the weights themselves form an arithmetic progression
$x_i=x_0+i d u$ for $i=0,\ldots,C$, with $\|u\|=1$ and $d>0$.
Their labels alternate. From each incoming weight, the successors must
visit these points in the indicated order or its reverse. Thus the all-neutral
block maps each weight to an endpoint and preserves its label.
Since $C$ is odd, $x_0$ and $x_C$ have opposite labels.
It follows that $F_0(x_0)=x_0$ and $F_0(x_1)=x_C$.
For a convex loss $\ell_e$, the all-neutral update is
$F_0(x)=x-\eta_e\nabla\ell_e(x)$ with $\eta_e>0$. Adding the first-order convexity inequalities at $x_0$ and $x_1$ \citep[Sec.~3.1.3]{boyd2004convex} gives $\langle \nabla\ell_e(x_1)-\nabla\ell_e(x_0),x_1-x_0\rangle\ge0$. Hence
\[
 \langle F_0(x_1)-F_0(x_0),x_1-x_0\rangle\le \|x_1-x_0\|^2 .
\]
The left side is $Cd^2$ and the right side is $d^2$, a contradiction.
Here we use the original weights in the inner product. The projection
above served only to order $S$. Together, the two arguments give a lower
bound of $C+m$ reachable states for convex losses in every case.

\paragraph{A scalar convex counter for all $C,m$.}
Let $R_m:\mathbb R\to[0,m-1]$ be the continuous $m$-periodic function
obtained by linear interpolation of $R_m(z)=z\bmod m$ at the integers.
It has slope $1$ on successive rising segments and $-(m-1)$ on the
segment returning to zero. Define
\[
 \ell_e(w)=\tfrac12 w^2-\int_0^w R_m(t)\,dt,\qquad
 \ell_a(w)=\ell_e(w)-Cw .
\]
Since $R_m$ is bounded, both losses grow quadratically at infinity. Their
derivatives are continuous and piecewise linear with slopes $0$ and $m$.
Thus both losses are convex with $m$-Lipschitz gradients. A unit step
along the negative mean frozen gradient gives $w'=R_m(w)+j$. From
$w=0$ all states are integers and $R_m(w')=(R_m(w)+j)\bmod m$, so
$R_m$ is an exact readout at every block boundary. For each reachable residue $r$ the
successors cover $r,r+1,\ldots,r+C$, giving the exact reachable set
$\{0,1,\ldots,C+m-1\}$. Thus $C+m$ states suffice. If $m$ divides $C$,
each residue has exactly $1+C/m$ representatives. In all cases the
readout has output separation one and Lipschitz constant $m-1$. The reachable set has diameter $C+m-1$.

\paragraph{An optimal nonconvex parity counter for odd $C\ge3$.}
Put $p(w)=R_2(w)=\operatorname{dist}(w,2\mathbb Z)$, the triangular wave
that labels even and odd integers by zero and one. Related triangular
waves occur in feedforward depth-separation constructions
\citep{telgarsky2016benefits}. For odd $C$ prescribe
\[
 F_0(w)=C p(w),\qquad F_C(w)=C(1-p(w)),\qquad
 F_j(w)=j+(C-2j)p(w).
\]
For $x=e,a$ take losses with derivatives $w-F_0(w)$ and $w-F_C(w)$,
respectively. Both derivatives are globally Lipschitz because $p$ is
$1$-Lipschitz. Since $p$ is bounded, the losses grow as $w^2/2+O(|w|)$ and
are bounded below. A unit step along the negative mean frozen gradient interpolates
the two endpoint maps to give exactly $F_j$. An even input weight goes
to $j$, and an odd one to $C-j$, whose parity is $1+j\pmod 2$ because
$C$ is odd. Starting from zero, we can reach any integer in $\{0,\ldots,C\}$
in one block, and all subsequent updates stay in this set.
The counter with readout $p$ therefore attains the minimum of $C+1$ reachable states
with output separation one and Lipschitz constant one. This completes the proof of Theorem~\ref{thm:cost}.

\paragraph{Separation of states with the same label.}
Suppose the readout is $\Lambda$-Lipschitz with output separation $D_o$.
Adjacent terms in~\eqref{eq:readout-line} have different labels,
so $\|V(W)\|\ge D_o/\Lambda$.
The endpoints of this progression give \eqref{eq:readout-diam}. Starting
at a reachable state of residue $r$, the choices $j=0,m,\ldots,m\lfloor C/m\rfloor$
all preserve $r$. Their weights are pairwise separated by at least
$mD_o/\Lambda$. The radius of any ball containing this residue class is therefore
at least $m\lfloor C/m\rfloor D_o/(2\Lambda)$, half the distance bound
between the endpoints of this list. We can reach residue $r$ in $r$
one-increment blocks, so every listed representative is reachable within $m$ blocks.

For parity, the convex counter has diameter $C+1$, one more than
the lower bound in~\eqref{eq:readout-diam}. The nonconvex counter for odd $C$
attains the bound exactly. In both counters, zero, one and two flips from any reachable
weight give three equally spaced successors with alternating labels.
An affine score at the middle point equals the mean of the two endpoint scores. If a fixed threshold assigns the same label to both endpoints, it must also assign that label to the middle point. Thus a linear classifier must misclassify at least one of the three successors. The readout $p$ gives all three labels correctly with output separation one.

We checked the convex counter for
$m\in\{2,3,4\}$ and $C\in\{2,4,8,16,32\}$. All $4{,}881$ transitions
across these fifteen settings produced the correct residue. For the two
additional parity examples at $C=5$, the six-state nonconvex counter and
the seven-state convex counter gave the correct label on all $36$ and
$42$ transitions, respectively.

\subsection{Linear updates with fixed row norms}\label{app:normalization}
Consider a single linear memory with frozen gradients and no momentum. After each block we rescale each row to a fixed norm $\rho>0$ that may depend on the row. We assume every row is nonzero before normalization.
For parity, take $C\ge2$, positive scalar retention and token-local writes. Suppose two distinct prototypes form an exact code. Choose a row for which the even and odd
prototypes have distinct values $x$ and $y$. Both have norm $\rho$.
Starting from the even prototype, apply a block with $j$ flips and let $h_j$ denote this row before
normalization. Exactness requires
$h_j=\tau_j x$ for even $j$ and $h_j=\tau_j y$ for odd $j$, with
$\tau_j>0$. Applying \eqref{eq:theta} at $j=1$ gives
\[
 2\tau_1 y=(\tau_0+\tau_2-\theta_1)x .
\]
Thus $x$ and $y$ are collinear. Since they are distinct with equal norm,
$y=-x$. Write $h_j=s_j x$. Positive scalar retentions give
$s_{j-1}+s_{j+1}-2s_j=\theta_j\ge0$. For $C\ge3$, the inequality
$2s_2\le s_1+s_3$ contradicts $s_2>0$ and $s_1,s_3<0$.

\paragraph{Periods under row normalization.}
Now allow arbitrary fixed write coefficients as in~\eqref{eq:linear-frozen}. Each row evolves independently. Repeating a block applies the same affine map $g(x)=xS+v$ to a given row before each normalization, with $S=S^\top$. Define
$H(x,y)=\langle y,xS\rangle+\langle v,x+y\rangle$. For three consecutive
states $x,y,z$ on the sphere with $g(y)\ne0$, we have
$z=\rho g(y)/\|g(y)\|$. Symmetry of $S$ and the identity
$\|z-x\|^2=2(\rho^2-\langle x,z\rangle)$ give
\[
 H(y,z)-H(x,y)=\langle z-x,g(y)\rangle
               =\frac{\|g(y)\|}{2\rho}\,\|z-x\|^2 .
\]
On a periodic orbit these nonnegative increments sum to zero. Since $g(y)\ne0$ at each step,
we must have $z=x$ for every row. The only periodic orbits of the matrix are therefore fixed points and two-cycles.

This energy argument is related to the period bound
for symmetric threshold networks \citep{goles1980periodic}.

\paragraph{An exact two-token parity code with positive retention.}
For a memory with one row, choose a unit vector $u$ and prototypes $u$ and $-u$.
Set $\gamma_a=.95$ and $\gamma_e=.3$. For each flip $a$, we use key $u$,
target zero and write coefficient $.8/C$. We set the write coefficient
of the neutral symbol to zero. At $C=2$, a block with $j$ flips multiplies
either prototype by $\gamma_a^j\gamma_e^{2-j}-.8j/2$. For
$j=0,1,2$ the multipliers are $.09,-.115,.1025$, respectively.
Normalizing the resulting row returns the starting prototype for even
$j$ and its opposite for odd $j$.

With signed gates of unit magnitude and zero writes, we can track parity
using the retention product alone. If only the flip symbol has negative
retention, the product is $(-1)^j$. If only the neutral symbol has
negative retention, it is $(-1)^{C-j}$. These signs agree for even
$C$ and differ for odd $C$, consistent with the gate signs in Section~\ref{sec:implementation}.

\paragraph{Jacobian symmetry in pretrained E$^2$-TTT.}
Fix the token inputs, gates, write coefficients and first fast-weight matrix of the MLP.
With momentum, gradient clipping and row normalization disabled, the update with frozen gradients
maps the second matrix $W$ in each head to $\Gamma W-\sum_t c_t\nabla\ell_t(W)$.
For twice differentiable losses, the Jacobian $J=\Gamma I-\sum_t c_t\nabla^2\ell_t(W)$
is symmetric, as is the Jacobian $J-I$ of the weight change.
If we hold the first matrix fixed throughout a sequential update, the chain rule gives a product
of symmetric Jacobians evaluated at successive weights. The product can be asymmetric when the factors do not commute.

For exact row normalization $N(z)=\rho z/\|z\|$ with fixed target norm $\rho$, let
$\hat z=z/\|z\|$ for $z\ne0$. Its derivative sends a perturbation
$h$ to $(\rho/\|z\|)(h-\hat z\langle\hat z,h\rangle)$, which
removes the radial component. If the update before normalization has a symmetric Jacobian,
the composite Jacobian is symmetric exactly when the update and normalization Jacobians commute.
The checkpoint uses the regularized scaling $\rho z/(\|z\|+\epsilon)$ with $\epsilon=10^{-5}$. At $z\ne0$ its derivative is
$\rho I/(\|z\|+\epsilon)-\rho zz^\top/(\|z\|(\|z\|+\epsilon)^2)$.
This matrix is also symmetric, so the same criterion applies. The parity and period results above assume exact normalization ($\epsilon=0$).

\section{Experimental Details}
\label{app:empirical}

\subsection{Numerical checks}\label{app:numerical}

\paragraph{Repeated affine maps.}
We tested the return identity and the trajectory diameter bound on $1{,}000$ affine maps in nine dimensions. We sampled the entries in one triangle of each matrix, including the diagonal, independently and uniformly from $[-.4,.4]$, then filled the other triangle by symmetry. We sampled each entry of the offset and the initial state uniformly from $[-1,1]$. Denoting the two sides of~\eqref{eq:closure} by $A,B$, we found a maximum relative residual $|A-B|/\max(1,A,B)$ below $10^{-14}$. On the same trajectories, inequality~\eqref{eq:span} held to numerical precision at $s=0$ and $k\in\{0,1,2,4,8\}$.

\paragraph{Cycle fitting.}
To isolate the effect of symmetry, we fit a single block map to all edges of an $m$-cycle and measured the maximum transition error in units of $D_{\min}$. For a linear memory with frozen gradients at $C=2$, the smallest error we found was $.004$ for a two-cycle and at least $.50$ for each of $m=3,4,6$. An affine map with a self-adjoint linear part gave the same pattern. With an unrestricted linear part, we obtained errors of at most $.02$ on all three longer cycles. In Table~\ref{tab:swaps}, we measure distances along a single trajectory.

\paragraph{Prototype errors and exact counters.}
For each modulus $m$ from $3$ through $128$, we evaluated all three transitions from each vertex of the regular polygon at $C=2$. The relative errors agreed with Theorem~\ref{thm:optimal} to within $10^{-13}$. For each of the nine moduli in Figure~\ref{fig:geometry} (right), we tested every integer block size from two through the upper endpoint of the displayed interval. The interpolated successors satisfied the error bound $U_{C,m}$ in all $286$ cases.

We enumerated the reachable states of the convex scalar counters for $2\le m\le16$ and $2\le C\le32$ and of the nonconvex parity counter for each odd $C$ in this range. Starting from zero, we tested every increment count at each reachable state. All $480$ transition graphs had the predicted number of states, and all $260{,}800$ transitions gave the correct label. These checks include the examples in Appendix~\ref{app:readout}.

\subsection{Training protocols and replay in linear memories}\label{app:replay}

We use one linear memory layer \citep{yang2025gated,li2026strict} with $32$-dimensional keys and values and a linear readout. We train the outer parameters with Adam \citep{kingma2015adam} and compare update rules within each protocol in Table~\ref{tab:training-protocol}. Unless otherwise stated, SD denotes the sample standard deviation across seeds.

\begin{table}[htbp]
\centering
\caption{Training settings for sequence models, with $L$ in tokens and seeds per condition.}
\label{tab:training-protocol}
\small
\setlength{\tabcolsep}{3.5pt}
\begin{tabular}{@{}llccrccr@{}}
\toprule
Experiment & Label timing & $L$ & $C$ & Steps & Batch size & Learning rate & Seeds \\
\midrule
Linear, matched write coefficients & Block start & 128 & 2 & 4000 & 32 & $3\times10^{-4}$ & 5 \\
Linear, gradient weighting & Current prefix & 128 & $1,2,8,32$ & 4000 & 64 & $10^{-3}$ & 3 \\
Linear, retention gates & Block start & 128 & $2,8$ & 4000 & 32 & $3\times10^{-4}$ & 3 \\
TTT-MLP variant & Block start & 64 & $2,8$ & 2500 & 64 & $3\times10^{-3}$ & 5 \\
\bottomrule
\end{tabular}
\end{table}

\paragraph{Matched write coefficients.}
For the comparison in Table~\ref{tab:matched}, we use seeds 0 through 4 and disable momentum, gradient clipping and row normalization. Let $G_i$ denote the gradient of the inner loss for token $i$ and $W$ the incoming weights. After the first token, the sequential update gives $Z=\gamma_1 W-1.98G_1(W)$. After the second, it gives $\gamma_1\gamma_2 W-1.98(\gamma_2G_1(W)+G_2(Z))$. The frozen sum replaces $G_2(Z)$ with $G_2(W)$. The frozen mean also divides the parenthesized sum by $1+\gamma_2$. At retention values of $.714107$ and $.604302$, each implementation agreed with its formula to within $3\times10^{-16}$.

\paragraph{Swap replay.}
We replay the swaps in the five sequential models from the $S_5$ position tracking task in Table~\ref{tab:matched}. Each training sequence begins with a BOS token and one swap, so we process the BOS token and $(12)$ before recording $W_0$ for Table~\ref{tab:replay}. We then repeat the pair $(12),(13)$ three times. With this prefix and zero-based indexing, the four boundary labels are $1,2,0,1$. We compute the relative residual as in Appendix~\ref{app:numerical}.

To test Proposition~\ref{prop:span} on longer trajectories, we set $s=0$ and $k=1,2,4,8$ in~\eqref{eq:span}. Both frozen rules satisfied the bound in all 20 comparisons across the five models. The sequential rule, which need not satisfy this bound, violated it in 15 comparisons. After 34 blocks, the trajectory diameters were about $26.7$ for the sequential rule, $1.31\times10^{11}$ for the frozen sum and $11.3$ for the frozen mean.

\paragraph{Gradient weighting with current-prefix labels.}
We compare uniform and suffix weights for frozen gradients \citep{zhang2025lact,zhong2026rethinking} with a sequential control that updates the memory after each token. In all three settings, the readout uses the current token and the block-start weights. At $C=1$, all three rules coincide. This shared baseline solved both tasks for all three seeds. Table~\ref{tab:longschedules} reports the values in Figure~\ref{fig:schedules} for larger blocks. At $C=32$, even the sequential control approached chance on both tasks.

\begin{table}[htbp]
\centering
\caption{Training accuracy with current-prefix labels by block size (mean $\pm$ sample SD over three seeds).}
\label{tab:longschedules}
\small
\setlength{\tabcolsep}{4pt}
\begin{tabular}{@{}llccc@{}}
\toprule
 & & & \multicolumn{2}{c}{Frozen gradients} \\
\cmidrule(l){4-5}
Task & $C$ & Sequential & Uniform weights & Suffix weights \\
\midrule
Parity & $2$  & $.752\pm.005$ & $.506\pm.006$ & $.505\pm.003$ \\
       & $8$  & $.565\pm.004$ & $.506\pm.004$ & $.507\pm.004$ \\
       & $32$ & $.520\pm.007$ & $.498\pm.002$ & $.497\pm.007$ \\
$S_5$ position tracking & $2$ & $.804\pm.005$ & $.237\pm.007$ & $.242\pm.001$ \\
       & $8$  & $.233\pm.039$ & $.208\pm.005$ & $.208\pm.005$ \\
       & $32$ & $.211\pm.007$ & $.216\pm.004$ & $.215\pm.006$ \\
\bottomrule
\end{tabular}
\end{table}

\paragraph{Scalar and channel-wise retention gates.}
We use $\exp(-\mathrm{softplus}(\cdot))$ for positive gates \citep{dugas2000incorporating} and $\tanh(\cdot)$ for signed gates. At $C=8$, a signed scalar gate solved parity in one of three runs, while signed channel-wise gates solved the two-bit task in all three. The sequential control solved parity in all three runs, the two-bit task in one and $S_5$ position tracking in two. To test whether the memory can represent both codes independently of training, we set the retention gate in each channel to $+1$ or $-1$ and all writes to zero. Both uniform and suffix weights then gave exact one- and two-bit codes at $C=2,8,32,128$.

\subsection{MLP training and gate interventions}\label{app:mlp-replay}

\paragraph{TTT-MLP variant.}
We adapt TTT-MLP \citep{sun2024learning} with 64 hidden units and token-dependent gates. The inner predictor is $f_W(z)=z+\mathrm{LN}(W_2\,\mathrm{GELU}(W_1z))$, with $W_1\in\mathbb R^{64\times32}$, $W_2\in\mathbb R^{32\times64}$ and parameter-free layer normalization \citep{hendrycks2016gelu,ba2016layernorm}. For token $x$, we use the inner loss $\tfrac12\|f_W(k_x)-v_x\|^2$ with a normalized key and a projected value. We average the token-local writes with frozen gradients, so each occurrence of $x$ has gradient coefficient $\beta_x/C$, where $\beta_x\in[0,2]$ is the learned write gate. We initialize the positive and signed retention gates near $.41$ and $.50$, respectively. For all three retention types, we train for 2500 steps on batches of 64 sequences of length 64 with block-start labels. All 30 models with frozen gradients satisfied the second-difference identity in~\eqref{eq:theta} to double precision.

\begin{table}[htbp]
\centering
\caption{Parity accuracy of the TTT-MLP variant with frozen gradients (mean $\pm$ SD over $n$ runs).}
\label{tab:mlpgates}
\small
\setlength{\tabcolsep}{5pt}
\begin{tabular}{@{}lllrccc@{}}
\toprule
 & & & & \multicolumn{3}{c}{Accuracy over all token positions} \\
\cmidrule(l){5-7}
Retention & $C$ & Outcome & $n$ & $L=128$ & $L=512$ & $L=4096$ \\
\midrule
Unit & 2 & Unsuccessful & 5 & $.525\pm.004$ & $.505\pm.001$ & $.501\pm.001$ \\
Unit & 8 & Unsuccessful & 5 & $.505\pm.011$ & $.505\pm.005$ & $.499\pm.002$ \\
Positive & 2 & Unsuccessful & 5 & $.509\pm.009$ & $.501\pm.002$ & $.499\pm.001$ \\
Positive & 8 & Unsuccessful & 5 & $.499\pm.015$ & $.503\pm.005$ & $.499\pm.001$ \\
Signed & 2 & Successful & 3 & $1.000\pm.000$ & $.963\pm.034$ & $.617\pm.026$ \\
Signed & 2 & Unsuccessful & 2 & $.522\pm.009$ & $.507\pm.002$ & $.500\pm.000$ \\
Signed & 8 & Successful & 3 & $1.000\pm.000$ & $1.000\pm.000$ & $.757\pm.079$ \\
Signed & 8 & Unsuccessful & 2 & $.503\pm.006$ & $.506\pm.007$ & $.500\pm.000$ \\
\bottomrule
\end{tabular}
\end{table}

We classify a run as successful if accuracy over all token positions reaches $95\%$ at $L=128$. We keep this classification fixed at longer lengths. We offset overlapping points in Figure~\ref{fig:mlp} and round means and standard deviations to three decimals in Table~\ref{tab:mlpgates}. At $C=1$, only one of the 15 runs (five per retention type) succeeded. This run used unit retention. With block-start labels, the sequential MLP control succeeded in one of five runs at $C=2$ and two of five at $C=8$.

\paragraph{Separation of parity states.}
To record the fast weights, we retrained the ten models with signed retention using their original seeds. All ten reproduced the original summary statistics. For Figure~\ref{fig:parity-geometry}, we score predictions only at block boundaries on new sequences. For Table~\ref{tab:mlpgates}, we score every token position on the original sequences.

At each block boundary, we flatten and concatenate the two fast-weight matrices. From 512 sequences of length 128, we estimate the mean state $u_q$ for each true parity $q$ and set $D=\|u_0-u_1\|$. For a fresh batch, let $S_q$ denote the states of parity $q$. We measure the minimum cross-class distance $\min_{x\in S_0,\,y\in S_1}\|x-y\|/D$ on 512 sequences at each of $L=128,512$, 128 at $L=1024$ and 32 at $L=4096$. The minimum depends on the sampled states, while $D$ stays fixed. For the relative one-step error $\delta/D$, we apply $F_0,F_1,F_2$ to both class means and take the maximum distance to the target mean in units of $D$ (Appendix~\ref{app:prototype-error}).

\begin{table}[htbp]
\centering
\caption{Learned gates and relative one-step error at the class means for the ten models with signed retention.}
\label{tab:individual}
\small
\begin{tabular}{@{}cccccccc@{}}
\toprule
$C$ & Seed & $\gamma_e$ & $\gamma_a$ & $\beta_e$ & $\beta_a$ & $\theta$ & $\delta/D$ \\
\midrule
2 & 0 & $-.9960$ & $-.9943$ & 1.789 & .669 & .000 & 3.398 \\
2 & 1 & $-.9958$ & $-.9895$ & 1.577 & 1.871 & .000 & 5.303 \\
2 & 2 & $+.9979$ & $-.9983$ & 1.765 & 1.798 & 3.985 & .0266 \\
2 & 3 & $+.9973$ & $-.9988$ & .332 & 1.902 & 3.984 & .0469 \\
2 & 4 & $-.9971$ & $+.9974$ & 1.780 & 1.838 & 3.978 & .0485 \\
8 & 0 & $+.9824$ & $+.9569$ & 1.804 & .169 & .001 & 9.574 \\
8 & 1 & $+.9838$ & $+.9857$ & .550 & .925 & .000 & 16.738 \\
8 & 2 & $+.9984$ & $-.9987$ & .151 & .094 & 3.950 & .0771 \\
8 & 3 & $-.9992$ & $+.9995$ & .181 & .021 & 3.976 & .3058 \\
8 & 4 & $-.9988$ & $+.9991$ & .047 & .065 & 3.964 & .0653 \\
\bottomrule
\end{tabular}
\end{table}

In Table~\ref{tab:individual}, $\gamma_x$ denotes the retention gate and $\beta_x$ the write gate for symbol $x$. We use token 1 for $e$ and token 2 for $a$ and compute $\theta=\gamma_e^{C-2}(\gamma_a-\gamma_e)^2$ before rounding. At each block size, some successful models assigned the negative gate to $e$ and others to $a$. The four unsuccessful models learned retention gates of the same sign and had large one-step errors at the class means.

\paragraph{Gate sign reversals and the BOS token.}
For each model, we use its accuracy with the original gates as the baseline in Table~\ref{tab:signs}. We reverse the signs of selected retention gates while holding their magnitudes, the write parameters and the readout fixed. For a block with $j$ flips and $C-j$ neutral tokens, reversing the sign of the gate for $e$ multiplies block retention by $(-1)^{C-j}$, while reversing the sign for $a$ multiplies it by $(-1)^j$. These factors agree for even $C$. Reversing both signs therefore preserves the block update because the token-local writes stay fixed. For blocks of data tokens, we measured zero change in the update at the recorded states in all ten models.

\begin{table}[htbp]
\centering
\caption{Parity accuracy before and after reversing the indicated retention gate signs.}
\label{tab:signs}
\small
\begin{tabular}{@{}ccccccc@{}}
\toprule
$C$ & Seed & Original gates & $e$ only & $a$ only & $e$ and $a$ & $e$, $a$ and BOS \\
\midrule
2 & 0 & .516 & .629 & .542 & .502 & .516 \\
2 & 1 & .518 & .634 & .645 & .515 & .518 \\
2 & 2 & 1.000 & .508 & .507 & 1.000 & 1.000 \\
2 & 3 & 1.000 & .507 & .507 & 1.000 & 1.000 \\
2 & 4 & 1.000 & .506 & .504 & 1.000 & 1.000 \\
8 & 0 & .494 & .457 & .516 & .501 & .494 \\
8 & 1 & .493 & .483 & .527 & .505 & .493 \\
8 & 2 & 1.000 & .509 & .491 & .000 & 1.000 \\
8 & 3 & 1.000 & .509 & .491 & .000 & 1.000 \\
8 & 4 & 1.000 & .509 & .491 & .000 & 1.000 \\
\bottomrule
\end{tabular}
\end{table}

The first block contains a beginning-of-sequence (BOS) token and only $C-1$ data tokens. Reversing the signs for $e$ and $a$ changes the sign of retention only in this block. Accuracy fell to zero in all three successful $C=8$ runs and remained perfect in all three successful $C=2$ runs (Table~\ref{tab:signs}). Reversing the sign of the BOS gate as well restored the original trajectory.

\subsection{One-step transitions and learned losses}\label{app:loss-experiments}

\paragraph{Direct optimization of prototype transitions.}
For Figure~\ref{fig:direct}, we fit each counter directly to its target transitions. We measure the maximum transition error in units of $D_{\min}$ and report the best restart. The MLPs have three-dimensional inputs and four hidden units. We use 32 restarts of 1200 steps each. We initialize the unrestricted affine maps near the identity and minimize squared error with 24 restarts of 2500 steps each. In a separate search, a linear memory with frozen gradients and positive retention gave a relative one-step error of $.379$ for parity, close to the $3/8$ lower bound in Appendix~\ref{app:prototype-error}.

\paragraph{Loss functions on a regular polygon.}
We compare the three losses in Table~\ref{tab:polygon-fit} at $C=2$ with unit retention and no row normalization. We take a unit step along the negative mean frozen gradient in each case. Our construction uses the cutoff in Appendix~\ref{app:geometry} with $R=\sin^2(\pi/m)$, $R_0=(R+D_{\min}/2)/2$ and $R_1=.9D_{\min}/2$. For the learned losses, we fit a separate MLP for each symbol. Each MLP has two hidden layers of 64 units with $\tanh$ activations and takes either raw coordinates or random Fourier features \citep{rahimi2007random,tancik2020fourier}. We train on every residue and increment count, using vertices and perturbed inputs with noise scale $.15D_{\min}$. We minimize the squared distance to the target prototype in units of $D_{\min}^2$. For each of five paired seeds, we train for 6000 steps with cosine decay from an initial learning rate of $.003$ \citep{loshchilov2017sgdr}.

To compute $E_m$, we test all $3m$ transitions from the vertices. The minimum relative one-step errors for quadratic losses are $B_{12}=1.6730$ and $B_{13}=1.7195$. To measure counting accuracy, we start at residue zero and carry the updated weights from one block to the next. At $L=4096$, the maximum relative errors along the sampled trajectories for our construction were $.1294$ and $.1197$ at moduli 12 and 13, respectively. With random Fourier features, the corresponding maxima averaged $.1817$ and $.1692$ across seeds. These values match the one-step results to the reported precision. Our construction guarantees the stated radius for every history, while we evaluate the learned losses on sampled sequences.

\subsection{Scalar counters and learned readouts}\label{app:decoder}

\paragraph{Fixed scalar memories.}
We hold the memory fixed and train only the readout for the three parity counters in Appendix~\ref{app:readout}. The convex counters at $C=4,5$ have six and seven reachable states, respectively. The nonconvex counter at $C=5$ has six. At each of the 19 starting states across these counters, the successor after one flip was the midpoint of the successors after zero and two flips.

For each readout in Figure~\ref{fig:decode}, we run 8000 Adam steps per seed across five seeds \citep{kingma2015adam} with cosine decay from an initial learning rate of $.02$ \citep{loshchilov2017sgdr}. We initialize the breakpoints of the 16 ReLU units \citep{nair2010rectified} at distinct locations across the interval of reachable weights. On the seven-state counter, only one of the five MLPs missed a label. It classified $83.3\%$ of the transitions correctly.

\paragraph{Joint training.}
We use a scalar memory with unit retention and learn a positive step size using softplus \citep{dugas2000incorporating}. For each symbol, we represent the derivative of the loss by linear interpolation at 25 knots. For convex losses, we use softplus to keep the increments between successive derivative values positive. For unrestricted losses, we leave these increments unconstrained. We vary the block size ($4$ or $5$), loss class and readout (linear classifier or ReLU MLP), giving eight settings with three random initializations each. Over 6000 steps, we increase the sequence length from 2 to 12 blocks, use a batch size of 128 and apply cosine decay from an initial learning rate of $.005$ \citep{loshchilov2017sgdr}.

\begin{table}[htbp]
\centering
\caption{Parity accuracy and weight clusters after joint training initialized from the convex counter.}
\label{tab:joint}
\small
\begin{tabular}{@{}clccccl@{}}
\toprule
$C$ & Readout & 12 blocks & 128 blocks & 1024 blocks & Clusters & Cluster centers \\
\midrule
4 & Linear classifier & .514 & .499 & .500 & 6 & Near integers 0 to 5 \\
4 & ReLU MLP & .931 & .933 & .933 & 6 & Near integers 0 to 5 \\
5 & Linear classifier & .502 & .500 & .499 & 15 & Noninteger \\
5 & ReLU MLP & 1.000 & 1.000 & 1.000 & 7 & Near integers 0 to 6 \\
\bottomrule
\end{tabular}
\end{table}

All 24 runs from random initialization stayed near chance at each test length. For the additional runs in Table~\ref{tab:joint}, we used the derivatives of the unit-step convex counter as initialization targets, $\ell'_e(w)=w-R_2(w)$ and $\ell'_a(w)=\ell'_e(w)-C$. Where the target derivative is constant, softplus approximates the zero increment with a strictly positive value. We report clusters of observed weights after training. At $C=5$, the weights clustered near the seven predicted integers with a ReLU MLP but shifted to noninteger values with a linear classifier. At $C=4$, both models produced six clusters. The MLP made errors in joint training even though it classified all six states correctly with the memory fixed (Figure~\ref{fig:decode}).

\subsection{Row normalization and checkpoint replay}\label{app:native}

\paragraph{Parity training.}
We train linear memories with scalar retention gates for $4000$ steps on sequences of length $128$, using block-start labels and a write gate in $[0,2]$ \citep{grazzi2025unlocking}. With row normalization, we rescale each row after every block to its norm in the learned initial state. Figure~\ref{fig:row-gates} counts runs with at least $99\%$ final training accuracy. We started with five seeds per setting except at $C=5$. With row normalization, we added ten seeds for positive retention at $C=2,3,4$ and for signed retention at $C=3$. At $C=5$, we tested only signed retention with row normalization, using ten seeds.

We repeated the three successful runs with positive retention to inspect the linear part $T_b$ in~\eqref{eq:linear-frozen} before row normalization. For each flip count $j=0,1,2$, let $S_j$ denote the symmetric matrix that acts on a row in this linear map. We measured the Rayleigh quotient $k^\top S_j k/\|k\|^2$ for the key $k$ with the larger write gate. The keys were nearly orthogonal in each run, with absolute cosine similarity at most $.043$. The neutral token had the larger write gate in two models and the flip token in one. In all three models, the quotient was positive for zero or two flips and negative for one.

\paragraph{Checkpoint and replay.}
We use the
\href{https://huggingface.co/zeyun-zhong/e2-ttt-mlp-340M-15B}{340M E$^2$-TTT checkpoint with MLP fast weights} \citep{zhong2026rethinking}.
The inner loss applies layer normalization \citep{ba2016layernorm} with learned scale and
bias to the output of the second linear layer of the MLP. The block applies RMSNorm
\citep{zhang2019rmsnorm} to its output activations. For a row with
initial norm $r_0$ and updated norm $r$, the
\href{https://github.com/zeyun-zhong/E2-TTT/blob/master/e2_ttt/ops/e2_ttt_mlp/chunk_momentum.py}{reference implementation}
uses the factor $r_0/(r+10^{-5})$. Appendix~\ref{app:normalization}
analyzes exact row normalization to the target norm $\rho=r_0$. To check our double-precision replay, we carried weights and momentum through four blocks of
$512$ tokens. The final weights matched those from the original forward pass in all 24 layers.

\paragraph{Jacobian asymmetry and token order.}
Let $U=J-I$ be the Jacobian of the weight change. We draw 24 independent pairs of standard Gaussian vectors $a,b$ to estimate $\|U-U^\top\|_F$ and $\|U\|_F$. For each matrix $M\in\{U-U^\top,U\}$, we use the identity $\mathbb E[(a^\top M b)^2]=\|M\|_F^2$ \citep[Lemma~2.1]{bujanovic2021norm}. At $C=64$, we probe layers $0,6,12,18,23$ at the initial fast weights. With momentum, gradient clipping and row normalization disabled, relative asymmetry at the original inner-loop learning rates was below $2\times10^{-5}$ for both update rules.

After multiplying these rates by $10^4$, we apply one random permutation to the tokens and their gates together. For each rule, we divide the Frobenius norm of the difference between the permuted and original updates by the Frobenius norm of the original update. This ratio ranged from $.49$ to $1.17$ for sequential updates and from $.0011$ to $.0055$ for updates with frozen gradients.

\paragraph{Second differences at $C=8$.}
In the same five layers at the original inner-loop learning rates, we use the inputs recorded at positions 3 and 11 as $a$ and $e$, respectively. Starting from the same $W$, we compare three eight-token blocks with $j=0,1,2$ copies of $a$ and $8-j$ copies of $e$. For head $h$, we compute $\theta_h$ from~\eqref{eq:theta} and set $(\Theta W)_h=\theta_h W_h$. We measure $\|R\|/\|W\|$ for $R=F_0(W)+F_2(W)-2F_1(W)-\Theta W$. The relative residual stayed below $8\times10^{-8}$ for the gradient update alone and $8\times10^{-6}$ for the full update. Since $\|\Theta W\|\le\max_h|\theta_h|\|W\|$, the distance from $F_1(W)$ to the midpoint of $F_0(W)$ and $F_2(W)$ is at most $(\|R\|+\max_h|\theta_h|\|W\|)/2$.

\paragraph{Paired comparisons at $C=512$.}
For Table~\ref{tab:row-pairs}, we use eight nonoverlapping windows of $2048$ tokens from the WikiText-103 validation set \citep{merity2017pointer}. We process the first block of each window with momentum, gradient clipping and row normalization enabled. We replay the second block in layers $2,6,11,15,20$ using the same incoming weights, momentum buffer, inputs and gates. Within each window--layer pair, we use the same 24 pairs of Gaussian probes across all four settings. In Table~\ref{tab:native-layers}, on and off refer to row normalization. The last column reports the mean relative weight change with and without row normalization when momentum and clipping are enabled.

\begin{table}[!htbp]
\centering
\caption{Relative asymmetry (mean $\pm$ SD) and relative weight change with row normalization on or off.}
\label{tab:native-layers}
\small
\setlength{\tabcolsep}{3.5pt}
\begin{tabular}{@{}cccccc@{}}
\toprule
 & \multicolumn{2}{c}{Momentum and gradient clipping on} & \multicolumn{2}{c}{Momentum and gradient clipping off} & $\|\Delta W\|_F/\|W\|_F$ \\
\cmidrule(lr){2-3}\cmidrule(lr){4-5}\cmidrule(lr){6-6}
Layer & On & Off & On & Off & On / Off \\
\midrule
2 & $(2.70\pm.5)\times10^{-2}$ & $(4.49\pm.6)\times10^{-10}$ & $(6.24\pm1)\times10^{-4}$ & $(6.57\pm1)\times10^{-12}$  & .0275 / .0964 \\
6 & $(6.23\pm1)\times10^{-2}$ & $(2.24\pm.9)\times10^{-9}$ & $(6.62\pm1)\times10^{-4}$ & $(1.69\pm.4)\times10^{-11}$  & .0313 / .128 \\
11 & $(5.31\pm1)\times10^{-2}$ & $(1.70\pm.5)\times10^{-8}$ & $(6.03\pm2)\times10^{-4}$ & $(1.11\pm.3)\times10^{-10}$  & .0423 / .101 \\
15 & $(6.95\pm2)\times10^{-2}$ & $(3.24\pm.7)\times10^{-8}$ & $(8.31\pm3)\times10^{-4}$ & $(2.02\pm.7)\times10^{-10}$  & .0399 / .0819 \\
20 & $(5.86\pm1)\times10^{-2}$ & $(6.55\pm2)\times10^{-8}$ & $(1.11\pm.4)\times10^{-3}$ & $(5.36\pm1)\times10^{-10}$  & .0356 / .0496 \\
\bottomrule
\end{tabular}
\end{table}

Without row normalization, mean relative asymmetry increased with depth across the five layers. Relative asymmetry stayed below $10^{-7}$ in every window even with momentum and clipping enabled. In that setting, removing row normalization increased the mean relative weight change in all five layers.

\end{document}